\documentclass[11pt]{article}

\usepackage[final]{acl}

\usepackage{times}
\usepackage{caption}
\usepackage{longtable}
\usepackage{xcolor}
\usepackage{latexsym}
\usepackage{booktabs,colortbl}
\usepackage{amsmath}
\usepackage{booktabs}
\usepackage{colortbl}
\usepackage{xcolor}
\usepackage{booktabs}
\usepackage{comment}
\usepackage{tikz,amsmath}
\usepackage{tabularx}
\usepackage{booktabs}
\usepackage{subcaption}
\usepackage{float}
\usepackage{pifont}
\newcommand{\cmark}{\ding{51}}
\newcommand{\xmark}{\ding{55}}
\newcommand{\pmark}{$\sim$}
\RequirePackage{silence}
\usetikzlibrary{positioning,arrows.meta,calc,backgrounds,shapes.geometric}

\usepackage[T1]{fontenc}

\usepackage[utf8]{inputenc}

\usepackage{microtype}
\usepackage{multirow}
\usepackage{inconsolata}

\usepackage{graphicx}

\title{Limited Benefits of Artificial Language Pre-pretraining \\ in Low-Resource Settings: Evidence from 19 Languages}

\author{
Francesca Padovani \quad
Jaap Jumelet \quad
Yevgen Matusevych \quad
Arianna Bisazza \\
Center for Language and Cognition (CLCG) \\ University of Groningen \\
\texttt{\{f.padovani, j.w.d.jumelet, yevgen.matusevych, a.bisazza\}@rug.nl}
}

\begin{document}
\maketitle
\begin{abstract}
Pre-pretraining language models on artificial languages has recently emerged as a way to induce structural biases that facilitate the learning of natural language. This strategy would be most valuable for low-resource settings, yet existing evidence is limited to English and a small set of other languages, and relies on large compute and data budgets. In this study, we test whether pre-pretraining benefits hold for English and 18 other typologically diverse languages on small models and less data. We pre-pretrain on \texttt{k-Shuffle Dyck}, the formal language most often adopted in prior work, as well as on linguistically motivated alternatives, including artificial languages tailored to the word order of each target language. We evaluate each model in terms of validation loss and language-specific grammatical knowledge.
Our results call into question the usefulness of pre-pretraining when data is scarce. Only with our largest model and dataset does pre-pretraining on \texttt{k-Shuffle Dyck} improve language modeling across all languages, and even then the gains do not carry over consistently to grammatical evaluation. Linguistically motivated pre-pretraining is even less reliable, with results varying across languages and seeds.
\end{abstract}

\begin{table*}[t]
\centering
\footnotesize
\setlength{\tabcolsep}{4pt}
\begin{tabular}{@{}l l l l l c c@{}}
\toprule
\multirow{2}{*}{\textbf{Study}} & \multirow{2}{*}{\textbf{Languages}} & \multirow{2}{*}{\textbf{Model}} & \multirow{2}{*}{\textbf{Data}} & \multirow{2}{*}{\textbf{Pre-pretraining}} & \multicolumn{2}{c}{\textbf{Benefit}} \\
\cmidrule(l){6-7}
 & & & & & \textbf{Loss} & \textbf{BLiMP} \\
\midrule
\multicolumn{7}{@{}l}{\scriptsize\textit{English only}} \\
\citet{ri-tsuruoka-2022-pretraining} & 1 & 6.9M & 1M & Dyck & \cmark & NA \\
\citet{hu-etal-2025-circuits} & 1 & 160M--1B & 0.66–1.6B & Dyck & \cmark & \cmark \\
\citet{mita2026language} & 1 & 1B & 1.6B & MP-STRUCT & \cmark & \cmark \\
\citet{jiang2026procedural} & 1 & 124M--1.3B & 0.66--6.6B & Dyck, Stack, Sort, Set, CA & \cmark & \cmark \\
\citet{lee2026training} & 1 & 0.4--1.6B & 9B & NCA & \cmark & NA \\
\citet{guo2026synthetic} & 1 & 160M--1B & 0.66--1.6B & Random RNNs & \cmark & NA \\
\citet{cheng2026logic} & 1 & 254M & 100B & Logical derivations & \cmark & \pmark \\
\citet{yamaguchi2026synthetic} & 1 & 0.5--7B & 21--100B & Dyck, MP-STRUCT, NCA, Set & NA & \pmark \\
\citet{stern2026rethinking} & 1 & 0.2--0.9B & 50M--50B & Dyck, NCA, code, DeclRef & \pmark & \pmark \\
\midrule
\multicolumn{7}{@{}l}{\scriptsize\textit{Beyond English}} \\
\citet{papadimitriou2020learning} & 1 & $\sim$34M & 100M & music, code, Dyck & \cmark & NA \\
\citet{papadimitriou-jurafsky-2023-injecting} & 3 & 124M & 63--129M & Dyck & \cmark & NA \\
\citet{riazhskykh2026instability} & 6 & 0.25--0.9B & 655M & Dyck & \pmark & NA \\
\citet{veitsman2026structural}$^{*}$ & 3 & 98M & $\sim$220M & music, PCFGs, NCA, proteins & \cmark & \xmark \\
\citet{mita2026principles}$^{*}$ & 3 & 124M & 100M & Dyck, MP-STRUCT & NA & \cmark \\
\citet{doggett2026miss}$^{*}$ & 3 & 98M--0.7B & 70M & PCFGs, proteins, crystals & \cmark & \pmark \\
\midrule
\textbf{Our work} & \textbf{19} & \textbf{39--124M} & \textbf{2.2--22M} & \textbf{Dyck, MP-STRUCT, PCFGs} & \pmark & \pmark \\
\bottomrule
\end{tabular}
\caption{Studies on pre-pretraining. Benefit on loss and BLiMP: \cmark{} improvement over no pre-pretraining, \pmark{} only in some settings or not reliably, \xmark{} no improvement, NA not available. (N)CA: (neural) cellular automata. $^{*}$One model trained jointly on three languages (BabyLM).}
\label{tab:related}
\end{table*}

\section{Introduction}

A rapidly growing body of work has proposed pre-pretraining language models on artificial data before pretraining them on natural language \citep{papadimitriou-jurafsky-2023-injecting, hu-etal-2025-circuits, mita2026language}, based on the intuition that a brief exposure to structured sequences may equip models with useful inductive biases, giving them a head start to learn natural languages faster. So far, however, this idea has been tested almost exclusively on English and a few other languages, and in settings that take full advantage of their abundant resources, with large models trained on large corpora \citep{hu-etal-2025-circuits, mita2026language, lee2026training, cheng2026logic, yamaguchi2026synthetic}.

Yet the practical potential of this approach resides precisely where such resources are missing. If pre-pretraining allows models to learn a natural language from less data, it holds particular promise for low-resource languages, where training material is scarce. Whether this promise holds in practice across a diverse set of natural languages, however, remains an open question. 

Systematically evaluating pre-pretraining on languages beyond English also opens the possibility of tailoring this phase to the typological features of each language. Many studies rely on \texttt{k-Shuffle Dyck}, designed to instill a bias toward hierarchical structure, a core property of human language. Beyond this shared property, though, languages differ considerably, and artificial languages that parametrize typological features of the target language, approximating some of its idiosyncrasies, might offer a more tailored transfer. In addition, the effects of pre-pretraining across languages have also become easier to assess, as minimal-pair benchmarks testing grammaticality in the style of BLiMP \citep{warstadt2020blimp} now exist for a larger number of languages.

Leveraging these benchmarks, we study pre-pretraining across 19 diverse languages, a substantially broader set than in prior work, pairing intrinsic evaluation (perplexity) with minimal-pair evaluation in each language and assessing whether pre-pretraining can still help when data is limited. First, we examine how its benefits depend on model and data size, pre-pretraining two Goldfish models \citep{chang2024goldfish} of 39M and 124M parameters on \texttt{k-Shuffle Dyck}, identified in prior work as the artificial language with the least language-specific bias \citep{papadimitriou-jurafsky-2023-injecting, hu-etal-2025-circuits, mita2026principles}, and then pretraining each model on 10MB or 100MB of natural language. Second, using the configuration with the clearest benefit, we compare \texttt{k-Shuffle Dyck} with the more linguistically motivated languages proposed by \citet{mita2026language,mita2026principles} and with artificial languages tailored to the word order of each target language.
Throughout, we evaluate both a model's final validation loss (relative to a non-pre-pretrained baseline) and its accuracy on  minimal-pair benchmarks, such as language-specific BLiMPs and MultiBLiMP \citep{jumelet-etal-2026-multiblimp}. We address two main research questions:
\begin{enumerate}
\item[\textbf{RQ1}] Do the benefits of \texttt{k-Shuffle Dyck} pre-pretraining reported for English hold with smaller model and data sizes, across a diverse range of languages?
\item[\textbf{RQ2}] Does linguistically motivated pre-pretraining, encoding richer syntactic structure and the word order of the target language, outperform \texttt{k-Shuffle Dyck} pre-pretraining across diverse target languages? 
\end{enumerate}

\noindent
We find that \texttt{k-Shuffle Dyck} pre-pretraining pays off only when the model is large enough and has enough natural language data to benefit from it, and even then we observe no consistent impact on grammatical evaluation. When tested with the same model size and data budget at which \texttt{k-Shuffle Dyck} performs best, the linguistically motivated pre-pretraining languages reduce the loss less than \texttt{k-Shuffle Dyck}, with effects that fluctuate across languages and seeds, providing largely negative evidence for the benefits of formal pre-pretraining for low-resource languages.

\section{Related Work}
\label{sec:related}

Research on pre-pretraining has grown rapidly over the past year, spanning diverse pre-pretraining data, scales, and target natural languages, with findings that do not always converge (see Table~\ref{tab:related}).

\paragraph{Pre-pretraining data}
Early work examines which properties of non-linguistic data transfer to natural language. \citet{papadimitriou2020learning} show that structured data such as music, code, and parentheses lower perplexity on natural language, and \citet{ri-tsuruoka-2022-pretraining} find that nested parentheses do so more than crossing ones, whereas \citet{papadimitriou-jurafsky-2023-injecting} report crossing dependencies to form the best inductive bias. More recently, \citet{hu-etal-2025-circuits} demonstrate that a brief exposure to \texttt{k-Shuffle Dyck}, which combines nested and crossing dependencies, lets a 1B-parameter model reach the same loss with a third fewer tokens and slightly improve BLiMP accuracy. \citet{mita2026language} match both gains with \texttt{MP-STRUCT}, a synthetic language based on the Minimalist Program \citep{chomsky1995minimalist}. Other studies pre-pretrain on procedural tasks such as sorting or stack manipulation \citep{jiang2026procedural}, sequences sampled from randomly initialized networks \citep{lee2026training, guo2026synthetic}, and formal logical derivations \citep{cheng2026logic}, with reported gains in perplexity, downstream tasks, and robustness to noisy data. Despite their variety, these approaches all design pre-pretraining data independently of the target natural language. 

\paragraph{Model and data scale}
Although pre-pretraining appears promising for low-resource settings, most studies test it at a scale of hundreds of millions to billions of parameters and training tokens. Asking whether its benefits persist at the upper end of this scale, with up to 7B parameters and 100B tokens, \citet{cheng2026logic} and \citet{yamaguchi2026synthetic} find that downstream gains hold but barely extend to grammatical evaluation. \citet{stern2026rethinking} reach a more cautious conclusion for large-scale training, finding that pre-pretraining never helps when it replaces part of a fixed natural language budget, and proves useful only with 50M to 100M natural language tokens when added on top of it. As in the studies mentioned in the previous paragraph, gains on BLiMP are negligible.

\paragraph{Beyond English}
Most of the studies above have English as their only target natural language. Among the few exceptions, \citet{papadimitriou2020learning} test transfer to Spanish, \citet{papadimitriou-jurafsky-2023-injecting} extend the evaluation to Japanese and Basque, and \citet{riazhskykh2026instability} use six languages, finding that gains fluctuate across seeds, tokenizers, and model sizes. All three studies, however, evaluate only perplexity, leaving linguistic evaluation untested. Concurrent work presented at BabyLM 2026 \citep{choshen2026babylm} uses a single multilingual model to learn English, Dutch, and Chinese; while \citet{veitsman2026structural} and \citet{doggett2026miss} find that pre-pretraining lowers the loss without improving BLiMP accuracy, \citet{mita2026principles} obtain small BLiMP gains for Dutch and Chinese by parametrizing \texttt{MP-STRUCT} with typological features of target natural languages. As these studies train a single model jointly on all three languages, however, they cannot isolate the effect of pre-pretraining from that of cross-lingual transfer.

\paragraph{This study} We address the low-resource setting that prior work has left largely unexplored. We pre-pretrain models of 39M and 124M parameters on artificial languages, and pretrain them on 10MB or 100MB of natural language, crossing model and data size to assess their interplay. We do so for 19 natural languages, training a separate model for each, and evaluating it on language-specific BLiMP-style benchmarks and MultiBLiMP.

\definecolor{cVP}{RGB}{0,114,178}
\definecolor{cPP}{RGB}{213,94,0}
\definecolor{cNP}{RGB}{0,158,115}
\definecolor{cRel}{RGB}{204,121,167}
\newcommand{\vp}[1]{\textcolor{cVP}{\textbf{#1}}}
\newcommand{\pp}[1]{\textcolor{cPP}{\textbf{#1}}}
\newcommand{\np}[1]{\textcolor{cNP}{\textbf{#1}}}
\newcommand{\rel}[1]{\textcolor{cRel}{\textbf{#1}}}
\newcommand{\off}[1]{\textcolor{gray}{#1}}
\newcommand{\tk}[3]{#1$^{\textsc{#2}}_{#3}$}

\begin{table*}[t]
\centering
\small
\setlength{\tabcolsep}{4pt}
\renewcommand{\arraystretch}{1.5}
\begin{tabular}{l l cccccccc}
& & \off{S} & \vp{VP} & \off{Comp} & \pp{PP} & \np{NP} & \rel{Rel} & \off{Case} & \off{VP\_Comp} \\
\midrule
English & \np{\tk{A}{}{35}} \tk{N}{pl}{108} \pp{\tk{P}{}{3}} \tk{N}{pl}{38} \rel{REL \tk{IV}{pl}{35}} SUB \vp{\tk{TV}{pl}{105}} \np{\tk{A}{}{14}} \tk{N}{pl}{138} OB
   & \off{L} & \vp{R} & \off{R} & \pp{R} & \np{L} & \rel{R} & \off{L} & \off{R} \\
Basque & \rel{\tk{IV}{pl}{35} REL} \tk{N}{pl}{38} \pp{\tk{P}{}{3}} \tk{N}{pl}{108} \np{\tk{A}{}{35}} SUB \tk{N}{pl}{138} \np{\tk{A}{}{14}} OB \vp{\tk{TV}{pl}{105}}
   & \off{L} & \vp{L} & \off{R} & \pp{L} & \np{R} & \rel{L} & \off{L} & \off{L} \\
Japanese & \rel{\tk{IV}{pl}{35} REL} \tk{N}{pl}{38} \pp{\tk{P}{}{3}} \np{\tk{A}{}{35}} \tk{N}{pl}{108} SUB \np{\tk{A}{}{14}} \tk{N}{pl}{138} OB \vp{\tk{TV}{pl}{105}}
   & \off{L} & \vp{L} & \off{L} & \pp{L} & \np{L} & \rel{L} & \off{L} & \off{L} \\
\midrule
\end{tabular}
\caption{\texttt{PCFG-order} sentence example, parametrized by the order switches of English, Basque, and Japanese. A = adjective, N = noun, P = adposition, IV/TV = intransitive/trans.\ verb, REL = relative marker, SUB/OB = subject/object case markers. 
Subscripts indicate the lemma index in the shared lexicon; superscripts indicate number (\textsc{pl} = plural). 
The color of a token refers to its order switch (L = left, R = right of the head). 
Gray switches are not used in this sentence since it has no complement clause, and S and Case do not vary across these three languages.}
\label{tab:example_sent1}
\end{table*}

\section{Target Languages}

This section introduces the natural languages on which our models are pretrained and evaluated. 
The choice of target languages determines how far our conclusions can extend. Since findings on English may not generalize to other languages, claims about the effectiveness of a pre-pretraining strategy warrant validation across a wide and diverse set of languages, and beyond intrinsic measures such as perplexity. This is increasingly feasible, as linguistic minimal-pair benchmarks in the style of BLiMP \citep{marvin-linzen-2018-targeted, warstadt2020blimp} now exist for a growing number of languages. We include every language for which such a resource is currently available, covering several branches of the Indo-European family, like Germanic (English, Danish, Swedish, Norwegian, Icelandic, Dutch), Romance (Italian), Slavic (Russian), and Indo-Aryan (Hindi, Urdu), alongside languages in other families: Turkic (Turkish), Japonic (Japanese), Sino-Tibetan (Chinese), Austronesian (Indonesian), Afro-Asiatic (Hebrew, Arabic), Dravidian (Tamil), and Niger--Congo (Swahili), as well as the isolate Basque -- see relevant papers and sources in Appendix~\ref{app:monoblimp}. 
While these minimal-pair benchmarks are not directly comparable, differing in size, coverage, and constructions, they provide a more concrete and interpretable measurement of language modeling improvements compared to perplexity. We complement the language-specific BLiMPs with MultiBLiMP \citep{jumelet-etal-2026-multiblimp}, which focuses on subject-verb agreement and covers 14 of our languages, excluding Chinese, Japanese, Indonesian, Swahili, and Norwegian.

\section{Experimental Setup}
We study how pre-pretraining on a variety of artificial languages affects pretraining of monolingual models on 19 natural languages, comparing it against a non-pre-pretrained baseline and a model pre-pretrained on additional in-domain text. 

\subsection{Artificial Languages}

\paragraph{k-Shuffle-Dyck} Often adopted to impart a generic hierarchical bias to language models, \texttt{k-Shuffle Dyck} \citep{suzgun-etal-2019-lstm} consists of sequences of $k$ bracket types in which every open bracket needs to be closed but different types may cross, as in \texttt{( [ ) ]}, akin to cross-serial dependencies of natural language. Having outperformed alternative pre-pretraining data in several prior works, it serves as our main formal pre-pretraining language. We set the vocabulary size $k$ to 64, following \citet{hu-etal-2025-circuits}, and the maximum sequence length to 512 during sequence generation to match the context size of our model architectures.

\paragraph{MP-STRUCT}
\citet{mita2026language} design \texttt{MP-STRUCT}, a formal language implementing the Minimalist operations Merge, Agree, and Move \citep{chomsky1995minimalist} to produce sequences with hierarchical structure, agreement, and long-distance movement. They also introduce \texttt{MP-STRUCT CORE}, a simplified non-lexicalized variant of \texttt{MP-STRUCT}. Since \texttt{MP-STRUCT} follows English syntactic settings by default, \citet{mita2026principles} propose \texttt{MP-STRUCT BCC}, where several grammar parameters are set according to the typological profiles of English, Dutch, and Chinese. We use all three variants as linguistically motivated points of comparison, capping sequence length at 512 tokens.

\paragraph{PCFG-order} We also experiment with artificial languages that mirror the word order profile of each target language.
To this end, we adopt the artificial probabilistic context-free grammars that were proposed by \citet{white-cotterell-2021-examining} and later used by \citet{kuribayashi-etal-2024-emergent} and \citet{arzt2026left} to investigate the inductive biases of various LM architectures. 
This set of languages, which we refer to as \texttt{PCFG-order}, can be parametrized by eight binary switches determining the order of various dependents relative to its head, namely: subject and verb (S), verb and object (VP), adposition and noun phrase (PP), noun and adjective (NP), relative clause and noun (Rel), case marker and noun (Case), complementizer and clause (Comp), and finite complement clause and governing verb (VP\_Comp).
For each of our 19 target languages, we set the first six switches following WALS \citep{wals}. Since Comp and VP\_Comp are not covered by WALS, we set them manually based on grammatical descriptions of each language.\footnote{For all other production rules, we use fixed, manually assigned weights taken from \citet{white-cotterell-2021-examining}.}
Table~\ref{tab:example_sent1} illustrates how \texttt{PCFG-order} is parametrized for three of our target languages. 
To test whether word distribution affects the benefit of pre-pretraining, we sample words from distributions that are uniform, Zipfian \citep{mandelbrot1953informational}, or log-linear, following \citet{ri-tsuruoka-2022-pretraining}.
This procedure results in three word distributions for each target language profile, with $3 \times 19 = 57$ languages in total.
Appendix~\ref{app:wals} lists the switch vector of each language with the WALS features and grammatical descriptions it is based on, and defines the three lexical distributions.

\subsection{Model Training}
\label{sec:experimental}

\paragraph{Models and Tokenizers} 
We train all models from scratch, using the 39M and 124M architectures of the Goldfish models \citep{chang2024goldfish}. While the original Goldfish suite pairs these sizes with 10MB and 100MB of data, respectively, we instead train each variant on both data budgets, adding the mismatched configurations (39M with 100MB, 124M with 10MB), so as to disentangle the contributions of model size and data size to the benefit of the pre-pretraining phase. For each language, the 10MB and 100MB of data are sampled from the training portion of \texttt{goldfish-models/fish-food}\footnote{\url{https://huggingface.co/datasets/goldfish-models/fish-food} merges \texttt{MADLAD-400}, \texttt{Glot500}, and the data of \citet{chang2311multilinguality} per language, deduplicated over 100-byte windows.} and scaled by the language's byte-premium factor \citep{chang2024goldfish}, which corrects for differences in the bytes needed to encode comparable amount of text, giving on average $\approx$2.2M and $\approx$22M tokens. 

On each sample, we train a \texttt{SentencePiece} tokenizer \citep{kudo2018sentencepiece} with a 50,000-token vocabulary, obtaining two tokenizers per language.
Following \citet{hu-etal-2025-circuits} and \citet{mita2026language}, we use the same tokenizer for pre-pretraining and pretraining with \texttt{k-Shuffle Dyck} and the \texttt{MP-STRUCT} variants.\footnote{We also tried a tokenizer trained on \texttt{k-Shuffle Dyck} during pre-pretraining, switching to the \texttt{SentencePiece} tokenizer for natural language training, but this setup performed worse and was not pursued further.} 
With our artificial languages, we instead pre-pretrain using a word-level tokenizer covering the grammar's terminal symbols and switch to the \texttt{SentencePiece} tokenizer for natural language pretraining. To handle the vocabulary change, we follow \citet{papadimitriou-jurafsky-2023-injecting} and reinitialize the embeddings by sampling rows of the pre-pretrained embedding matrix with replacement, which \citet{wu2023oolong} show to transfer better than random initialization, even across unrelated vocabularies.

\paragraph{Pre-pretraining and pretraining steps} We pre-pretrain each model for 500 steps and then pretrain it for 10 epochs on natural language, following \citet{hu-etal-2025-circuits}, who identify 500 steps as the optimal pre-pretraining budget for \texttt{k-Shuffle Dyck}, and \citet{mita2026language}, who adopt the same budget. We compare each condition against a baseline trained from scratch for the same 10 epochs without pre-pretraining. We also pre-pretrain separate models for 500 steps on in-domain data, namely unseen text sampled from the same target-language corpus, to test whether pre-pretraining offers any advantage over exposing the model to more target-language text. We adopt the same hyperparameters as \citet{hu-etal-2025-circuits}, except for the maximum sequence length, which we adjust to 512 to match our model architecture. Hyperparameter values are reported in Appendix~\ref{app:hyperparameters}. Each configuration is run with three seeds, and all results are averaged across them.

\subsection{Evaluation Metrics}
We assess the quality of each model through its final validation loss, and its accuracy on BLiMP-style minimal-pair benchmarks for every language.

\paragraph{Loss reduction}
Prior work framed the effectiveness of artificial language pre-pretraining in terms of data efficiency, using the Marginal Rate of Substitution and the Efficiency Gain of \citet{hu-etal-2025-circuits}, which quantify how much natural language a model can forgo after exposure to structured sequences. We depart from these two metrics because they measure data savings and are poorly comparable across different training corpus sizes. Data savings matter little in low-resource scenarios, where pre-pretraining becomes useful only if it helps a model make more out of the available data. We therefore compare each pre-pretrained model with a baseline trained on the same natural language data without pre-pretraining. For each run, we take the lowest validation loss across checkpoints and average it over seeds to obtain $L_{\text{PPT}}$ and $L_{\text{base}}$, from which we compute the loss reduction

{\setlength{\abovedisplayskip}{6pt}\setlength{\belowdisplayskip}{6pt}%
\begin{equation}
\text{LR} = \left(1 - \frac{L_{\text{PPT}}}{L_{\text{base}}}\right) \times 100.
\label{eq:lr}
\end{equation}}%

\noindent Positive values imply that pre-pretraining leads to a better model than the baseline. Comparing each model with its own baseline at their best checkpoint makes LR independent of training length and comparable across model and data sizes.

\paragraph{BLiMP and MultiBLiMP accuracy}
In each of these benchmarks, accuracy is the proportion of all minimal pairs (regardless of paradigm) for which the model assigns a higher log-probability to the grammatical sentence. To assess whether pre-pretraining improves linguistic evaluation, we compute the difference in accuracy ($\Delta$) between each pre-pretraining condition and the baseline, in percentage points (pp). For each run, accuracy is taken at the checkpoint with the lowest validation loss, the same one used to compute loss reduction.

\section{Results}
\label{sec:results}
\begin{figure}[t]
\centering
\captionsetup{font=footnotesize}
\includegraphics[width=1\columnwidth]{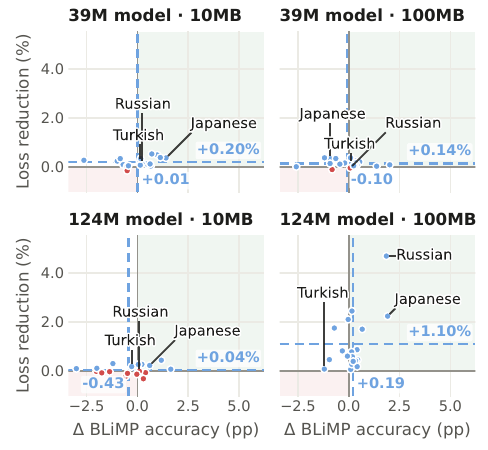}
\caption{k-Shuffle Dyck pre-pretraining across model sizes (rows) and data sizes (columns). Each dot is a language (mean of 3 seeds). \textit{y}: loss reduction relative to the baseline. \textit{x}: change in language-specific BLiMP accuracy. Green region: improvement on both. Dashed lines: means across languages.}
\label{fig:rq1_matrix}
\end{figure}


We report loss reduction and $\Delta$ BLiMP first for \texttt{k-Shuffle Dyck} across model and data sizes (RQ1), and then for the linguistically motivated pre-pretraining languages, using only the best model and data configuration from RQ1 (RQ2).

\subsection{RQ1: Impact of Model and Data Size}
\label{sec:rq1}
To address RQ1, we first examine how the effect of \texttt{k-Shuffle Dyck} pre-pretraining changes across the four configurations of model and data size. For each language, Figure~\ref{fig:rq1_matrix} plots loss reduction (LR) against the change in language-specific BLiMP accuracy, so that positive values on both axes indicate an improvement. Full results for all experiments are provided in Tables~\ref{tab:main_comparison_39m} and ~\ref{tab:main_comparison_124m}
of Appendix~\ref{app:additional}.

\paragraph{Loss reduction} Figure~\ref{fig:rq1_matrix} shows that \texttt{k-Shuffle Dyck} pre-pretraining consistently reduces the final loss only for the larger model in combination with the larger natural language corpus, but not for the other configurations. With the 39M-parameter model, regardless of the data size, pre-pretraining reduces the final loss by less than 0.5\% for nearly every language. In the 124M/10MB setting, the change is equally small, and for about half of the languages the final loss is even slightly worse than the baseline. By contrast, in the 124M/100MB configuration, \texttt{k-Shuffle Dyck} pre-pretraining lowers the final loss for all 19 languages, by 1.1\% on average, with 4.7\% for Russian and 2.2\% for Japanese. 

These results counter our expectation that pre-pretraining would matter most when natural language data is scarce and possibly insufficient to acquire linguistic structure.
While \citet{hu-etal-2025-circuits} find positive results with 160M--1B tokens and \citet{stern2026rethinking} still observe gains at 50--100M tokens, our results suggest that at our smaller scales, below ~20M tokens, the inductive bias can no longer be exploited, and the gains disappear. In-domain pre-pretraining, on the other hand, lowers the final loss for every language and configuration, with larger reductions than \texttt{k-Shuffle Dyck} in nearly all cases (e.g., 2.4\% vs.\ 1.1\% in the 124M/100MB setting, see Figure~\ref{fig:rq1_id_matrix} in Appendix~\ref{app:additional}). 
This finding agrees with \citet{veitsman2026structural}, who also report more benefits from pre-pretraining on natural language than on structured data, but disagrees with \citet{hu-etal-2025-circuits}, who find \texttt{k-Shuffle Dyck} more effective than a matched amount of in-domain text. We attribute the advantage of in-domain pre-pretraining in our setup to the proportion of unseen text it adds to the baseline: its 500 steps contribute $\sim$8.2M new tokens, four times our 10MB corpus and about 40\% of the 100MB one, but only a small fraction of the $\sim$650M pretraining tokens of \citet{hu-etal-2025-circuits}. At our scale, in-domain pre-pretraining thus acts less as a source of structural bias than as an extension of the training corpus.

\begin{figure*}[t]
\centering
\captionsetup{font=footnotesize}
\includegraphics[width=\textwidth]{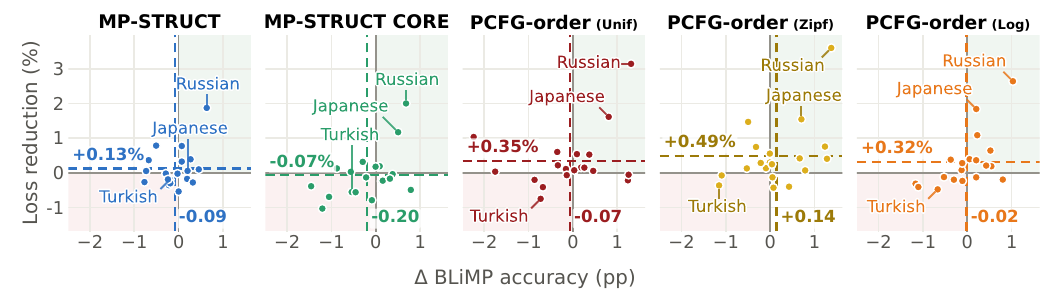}
\caption{Linguistically motivated pre-pretraining languages (124M/100MB configuration), plotted as in Figure~\ref{fig:rq1_matrix}. From left to right: \texttt{MP-STRUCT}, \texttt{MP-STRUCT-CORE}, and \texttt{PCFG-order}  with uniform, Zipfian, and log-linear lexicons.}
\label{fig:rq2}
\end{figure*}

\paragraph{Minimal pair evaluation}
Turning to the \textit{x}-axis of the plots in Figure~\ref{fig:rq1_matrix}, lower loss after \texttt{k-Shuffle Dyck} rarely comes with higher BLiMP accuracy, in line with prior work \citep{veitsman2026structural, stern2026rethinking, yamaguchi2026synthetic, doggett2026miss}. Even in our largest 124M/100MB setting where the loss drops the most, BLiMP accuracy changes only marginally in either direction for nearly all languages, with only Russian and Japanese reaching a 1.9 pp gain. MultiBLiMP results targeting subject-verb agreement are similarly mixed (see Appendix~\ref{app:rq1} 
for details).

\subsection{RQ2: Linguistically Motivated Pre-pretraining}
We test the linguistically motivated artificial languages only with the largest 124M/100MB configuration where \texttt{k-Shuffle Dyck} pre-pretraining yields the most consistent loss reduction.

\paragraph{MP-STRUCT variants}
As Figure~\ref{fig:rq2} shows, both \texttt{MP-STRUCT} variants are clearly less effective than \texttt{k-Shuffle Dyck} in our setting. Whereas \texttt{k-Shuffle Dyck} pre-pretraining reduces the final loss for every language (by 1.1\% on average), the two \texttt{MP-STRUCT} variants leave it close to the baseline for nearly all languages, and even increase it for some, including English, the language for which they were originally designed. Only Russian and Japanese show a more pronounced loss reduction, which nonetheless remains below that obtained with \texttt{k-Shuffle Dyck}. Effects on grammaticality are highly scattered. Language-specific BLiMP accuracies increase for some languages and decrease for others without a discernible pattern. On MultiBLiMP, changes are more often slightly positive than negative, although they remain small (Table~\ref{tab:mp_variants_124m_100mb} in Appendix~\ref{app:additional}). These results contrast with the original study by \citet{mita2026language}, who found both variants to provide gains similar to those of \texttt{k-Shuffle Dyck} on English with the much larger Pythia-1B. 

We additionally evaluate the third variant, \texttt{MP-STRUCT BCC}, on English, Dutch, and Chinese and find that, relative to \texttt{MP-STRUCT}, it slightly improves BLiMP accuracy for all three languages, but the gains for English are negligible (see Appendix~\ref{app:bcc} for detailed results).

\paragraph{PCFG-order}
As Figure~\ref{fig:rq2} shows, the effect of \texttt{PCFG-order} on the final loss varies considerably across languages, much like the \texttt{MP-STRUCT} variants. Only two languages, Russian and Japanese, benefit consistently in both loss and BLiMP accuracy across the three lexicons. Even with Zipfian sampling, the most effective of the three, the mean loss reduction remains well below that of \texttt{k-Shuffle Dyck} (0.49\% vs.\ 1.1\%). Effects on BLiMP and MultiBLiMP are again mixed. 
Aligning the pre-pretraining language with the word order of the target language thus shows some potential, approaching \texttt{k-Shuffle Dyck} for a few languages, but no consistent advantage overall. 
To isolate the impact of word-order customization, we run two extra experiments where the order of the pre-pretraining language is mismatched with respect to that of the target natural language. For this we choose English and Japanese given their very different order profiles. 
For Japanese, the mismatched, English-tailored pre-pretraining lowers the loss more in every seed (matched 1.61\% vs.\ mismatched 2.18\%) but improves BLiMP less (+0.80 vs.\ +0.30 pp). For English, it is the matched language that lowers the loss more (0.22\% vs.\ $-$0.09\%) while improving BLiMP less ($-$0.34 vs.\ +0.19 pp). Thus, matching the word order of the pre-pretraining language to that of the target natural language brings no robust advantage. This suggests that the limited gains of \texttt{PCFG-order} are more likely to stem from its underlying grammar, whose limited expressivity may offer too weak a signal for pre-pretraining.

\paragraph{PCFG-order lexicon} Varying the lexicon sampling technique of \texttt{PCFG-order}  makes little difference. Contrary to our expectations, the log-linear lexicon, which encodes dependencies between lexical items and should therefore ease transfer to natural language, performs worst (0.32\%), while the Zipfian lexicon is only marginally better than the uniform one (0.49\% vs.\ 0.35\%). These differences are too small to support firm conclusions, and prior work is similarly inconclusive \citep{papadimitriou-jurafsky-2023-injecting, veitsman2026structural}.

\subsection{Beyond Aggregate Accuracy}
\label{sec:beyond}

The aggregate BLiMP accuracy examined so far averages over many syntactic phenomena, which may respond differently to pre-pretraining, and therefore cannot reveal whether this initial phase affects all of them or only a subset. To take a closer look at what happens at the level of individual phenomena, we focus on Russian, Japanese and Turkish, for which every pre-pretraining setup shifts BLiMP accuracy in the same direction relative to the baseline, leading to an improvement for Russian and Japanese (positive $\Delta$BLiMP) and to a regression for Turkish (negative $\Delta$BLiMP).

\begin{figure}[t]
\centering
\captionsetup{font=footnotesize}
\includegraphics[width=\columnwidth]{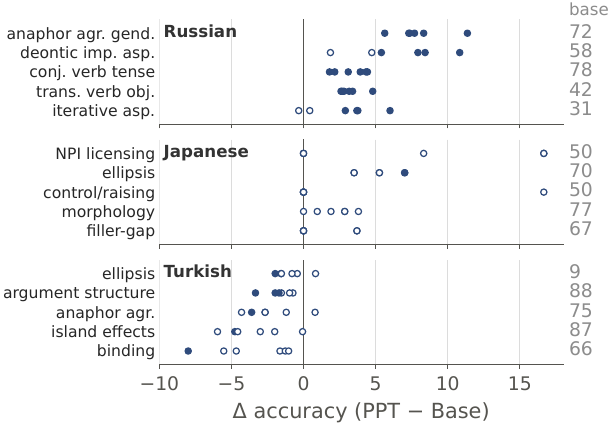}
\caption{Change in accuracy over the baseline for the top-performing phenomena in Russian and Japanese and the worst-performing ones in Turkish (124M/100MB setup). Each dot is a pre-pretraining condition, solid if all three seeds change accuracy in the same direction, hollow otherwise. Right grid: baseline accuracy averaged over three seeds.}
\label{fig:paradigms_three}
\end{figure}

Figure~\ref{fig:paradigms_three} shows the five top-performing phenomena in Russian and Japanese and the five worst-performing ones in Turkish. 
In Russian, the largest improvements are found in anaphor agreement, aspect and tense, and transitive argument structure, and the three seeds mostly agree in direction within each pre-pretraining condition (solid dots). 
In Japanese, the top phenomena show larger changes than in Russian, up to 17 points, but seeds rarely agree in direction (hollow dots). Most of these phenomena contain very few minimal pairs (two for control/raising and four for NPI licensing), so a single pair classified differently in one seed alters accuracy by several points, and different pre-pretraining conditions often reach identical scores. In Turkish, the decline concentrates in binding, island effects and anaphor agreement, yet it also varies considerably among seeds within each condition. Of the three languages examined, only Russian shows aggregate improvements that reflect consistent gains on specific phenomena across pre-pretraining conditions.\footnote{To rule out a quirk of the training data, we replicated the 124M/100MB experiments for Russian on a second, different 100MB sample and obtained similar results.} We hypothesize that random initialization provides a particularly poor starting point for the Russian baseline, which pre-pretraining mainly compensates for.

\section{Discussion and Conclusions}
\label{sec:conc_disc}
After yielding positive results on English, pre-pretraining has attracted growing research interest but its usefulness for other languages under low-resource budgets remains largely unknown. 
We investigate the practical potential of pre-pretraining models on various types of artificial language for 19 typologically diverse natural languages under low-resource data budgets.
Contrary to our expectations, the formal bracket language \texttt{k-Shuffle Dyck} reduces validation loss for every language only in the larger 124M/100MB setup, and its benefits vanish with smaller models and less data. Pre-pretraining on linguistically motivated artificial grammars is even less reliable, even when the grammars are adjusted to resemble the word order of the target natural language.

Complementing concurrent work by \citet{stern2026rethinking}, who show that pre-pretraining benefits diminish as compute and data grow, we find that they also vanish when models and corpora are too small. Pre-pretraining may thus pay off only within a narrow window, whereas we expected it to help most where resources are scarce. Within this window, \texttt{k-Shuffle Dyck} most effectively lowers validation loss, but its impact on BLiMP-style evaluation remains less clear. Our pre-pretrained models largely fail to beat the baseline in aggregate BLiMP accuracy, regardless of which artificial language is used.
Interestingly, three of our 19 target languages stand out: Russian and Japanese consistently benefit from pre-pretraining, whereas Turkish consistently degrades. Zooming in on the minimal pair results, we find that these effects vary considerably among random seeds and, except for Russian, are not attributable to specific linguistic constructions.

This instability may reflect the forgetting effect that \citet{stern2026rethinking} observe in their models after switching to natural language training, which they prevent by interleaving synthetic and natural data throughout the whole training process. The effect of this strategy on linguistic evaluation remains to be tested. 
As a complementary direction, future work could consider different, more data-driven methods to construct the artificial language: for example,  the approach of \citet{jumelet-zuidema-2023-transparency}, who generate sentences from a PCFG induced from a treebank. Such an approach has not been used for pre-pretraining and remains for now confined to English.

For low-resource languages lacking treebanks and parsers, grammar books and dictionaries may offer an alternative sources of linguistic knowledge. It has been proposed that LLMs might acquire partial knowledge of a language from these resources \citep{perez-ortiz-2026-research} or use them to generate structurally balanced synthetic data \citep{nakashole-2026-grammar}, though both routes require models already able to follow instructions or learn in context, unlike the small ones we train from scratch in this study. 

For now, evidence that pre-pretraining helps diverse languages in low-resource settings remains largely negative, and our findings show that its benefits should be assessed across many languages and beyond validation loss before concrete improvements are claimed.


\section*{Limitations}
In our work we deliberately adopt the hyperparameters of \citet{hu-etal-2025-circuits} for both pre-pretraining and pretraining, so that our results remain directly comparable with prior work. Since pre-pretraining benefits can depend on such choices, including weight initialization \citep{stern2026rethinking}, future work could try tuning the hyperparameters to smaller models and corpora, and possibly to individual languages, to further clarify the potential of pre-pretraining in this regime. 

Beyond hyperparameters, tokenization is another factor that may shape the effect of pre-pretraining. For every language, we train separate tokenizers on the 10MB and the 100MB corpus. Since our pre-pretraining languages are encoded as sequences of digits, their segmentation depends on how well numbers are represented in each tokenizer's vocabulary, which in turn reflects their frequency in its training data. As a result, the same pre-pretraining sequence can be split into a different number of subtokens across languages and data sizes. This variation, however, bears no clear relation to the effects of pre-pretraining, as languages and data sizes with more fragmented sequences do not systematically benefit more or less than the others from the pre-pretraining phase. Still, how tokenization interacts with pre-pretraining data is an open question that merits closer examination.

Finally, the grammar underlying \texttt{PCFG-order}, which we adapt from \citet{white-cotterell-2021-examining}, comes with several limitations. Its vocabulary is small across all word classes, and although our log-linear lexicon makes word choices within a sentence partly dependent on each other, it is an early and simplified attempt that captures only a fraction of the lexical and semantic relations that shape human language. Likewise, its sentence-structure rules generate only a limited number of constructions, offering less syntactic variation than what the target languages display.  Its word order is also somewhat rigid, as each dependent-head relation is fixed to a single direction, whereas some languages allow flexible or mixed orders, such as Dutch, which places the verb in second position in main clauses but at the end of subordinate clauses. These limitations may partly account for the modest gains of \texttt{PCFG-order}, and a grammar that better reflects the properties of each target language could help clarify whether pre-pretraining benefits from being tailored to the target language.

\section*{Acknowledgments}
This publication is part of the project `Polyglot Machines' (VI.Vidi.221C.009) funded by the Talent Programme of the Dutch Research Council (NWO).
The authors thank the members of the InCLow and GroNLP group at the University of Groningen for their useful feedback.


\bibliography{custom}

\appendix

\section{Language Specific BLiMP Benchmarks}
\label{app:monoblimp}
Table~\ref{tab:monoblimp} lists the monolingual BLiMP-style benchmarks used to evaluate each target natural language. In all cases, a minimal pair counts as correct when the model assigns a higher log-probability to the grammatical sentence, computed as the sum of its token log-probabilities, including the end-of-sentence token. Danish and Chinese require specific mention, as their benchmarks needed adaptations.

\paragraph{Danish.} DaLA \citep{barmina2025dala} was designed for binary acceptability classification, with each incorrect sentence derived from a correct one through a single corruption (e.g., a gender flip or a word swap), but without a link to its source. We reconstruct the minimal pairs by matching each incorrect sentence to its most similar correct one, first by word overlap and then at the character level, which gives 3,828 pairs over 16 corruption types.

\paragraph{Chinese.} In ZhoBLiMP \citep{liu2026systematic}, 30-40\% of the pairs differ in length, which biases summed log-probability toward the shorter sentence and mean log-probability toward the longer one. Following the authors, we divide the log-probability of each sentence $s$ by $|s|^{\alpha}$, where $|s|$ is the number of scored tokens and $\alpha$ sets the degree of length normalization, from none ($\alpha = 0$, summed) to full ($\alpha = 1$, mean). We use $\alpha = 0.5$, which \citet{liu2026systematic} find to minimize the residual length bias robustly across 20 models of different sizes and tokenizers.
 
\begin{table}[h]
\centering
\begin{tabular}{ll}
\toprule
\textbf{Language} & \textbf{Source} \\
\midrule
English & \citet{warstadt2020blimp} \\
Dutch & \citet{suijkerbuijk2025blimp} \\
Swedish & \citet{sjons2026swedish} \\
Danish & \citet{barmina2025dala} \\
Icelandic & \citet{armannsson-etal-2025-icelandic} \\
Italian & \citet{bressan2026blimpit}, \\
        & \citet{barbini-etal-2025-blimp} \\
Russian & \citet{taktasheva-etal-2024-rublimp} \\
Hindi & \citet{kryvosheieva2025controlled} \\
Urdu & \citet{adeeba-etal-2026-urblimp} \\
Turkish & \citet{basar-etal-2025-turblimp} \\
Japanese & \citet{someya-oseki-2023-jblimp} \\
Chinese & \citet{liu2026systematic} \\
Indonesian & \citet{leong2023bhasa} \\
Tamil & \citet{leong2023bhasa} \\
Basque & \citet{kryvosheieva2025controlled} \\
Hebrew & \citet{gelboim2025tafberta} \\
Swahili & \citet{kryvosheieva2025controlled} \\
Arabic & \citet{alrajhi-etal-2022-assessing} \\
Norwegian & \citet{jentoft-samuel-2023-nocola} \\
\bottomrule
\end{tabular}
\caption{Paper and source for the monolingual BLiMP-like benchmarks used for each language.}
\label{tab:monoblimp}
\end{table}

\section{Inferring Word-Order Switches}
\label{app:wals}

Each artificial language is defined by a vector of eight binary switches, each fixing the relative order of a head and its dependent. By convention, 0 places the dependent before the head and 1 after it, so that a vector of zeros corresponds to a consistently head-final language and a vector of ones to a consistently head-initial one. Table~\ref{tab:switches} lists the switches and the resulting vector for each language.

\paragraph{WALS features} Six switches are derived from the World Atlas of Language Structures \citep{wals}. We match each of our 19 languages to its WALS entry, disambiguating languages where needed (e.g., Chinese to Mandarin, Hebrew to Modern Hebrew, Arabic to Modern Standard Arabic), and collapse each feature to a binary value. These features are the order of subject and verb (82A, SV), object and verb (83A, OV), adposition and noun phrase (85A, PP), adjective and noun (87A, Adj), and relative clause and noun (90A, Rel), and the position of case affixes (51A, Case). For example, OV is set to 0 for ``OV'' and to 1 for ``VO''.
When a language has no WALS value for a feature, or its value does not map onto either side of the switch (e.g., \textit{No dominant order}, \textit{No case affixes}), we infer it from related languages. We take the majority value among WALS languages of the same genus (e.g., Germanic), and if none has a mappable value or the vote is equal for the two switch values, we back off to the family (e.g., Indo-European) and then to the macroarea (e.g., Eurasia). This affects 17 of the 114 values, marked in Table~\ref{tab:switches} with the level used. Dutch, for instance, has no dominant order of object and verb in WALS, being V2, and receives the Germanic majority value. Case is the most affected feature, as seven languages (English, Dutch, Swedish, Italian, Chinese, Indonesian, and Urdu) have no case affixes at all. Since the grammar marks subjects and objects with a placeholder in every language, we still need to position it, and we do so with the same back off, so that the value reflects related languages rather than the language itself.

\paragraph{Complementizer and complement clause} WALS has no feature for the position of the complementizer relative to the clause it introduces, so we set this switch for each language individually. Combining Grambank's complementizer-position features GB421 and GB422 \citep{skirgardGrambankRevealsImportance2023} with grammatical descriptions where Grambank is incomplete, we identify a preferred order, preposed or postposed, for 17 languages. For Chinese and Basque, no preferred order could be established, so we consider both. For each of the two languages, we generate one \texttt{PCFG-order} corpus with a preposed complementizer and one with a postposed complementizer, and pre-pretrain a separate model on each. Both models are then pretrained on the same natural language data and evaluated, and we report the average of their results.
The position of a finite complement clause relative to its matrix verb is likewise absent from WALS. Whereas \citet{white-cotterell-2021-examining} tie it to the order of object and verb by construction, we follow \citet{arzt2026left} in treating it as a separate switch. The two orders are typologically correlated \citep{Dryer1992TheGW}, but not always identical. We therefore set VP\_Comp equal to OV by default, and depart from it only where the descriptive literature documents a clear mismatch. This is the case for Hindi and Urdu, which are verb-final but place finite complement clauses after the verb \citep{subbarao2012south}.

\paragraph{Lexical distributions} While the switch vector fixes the word order of each \texttt{PCFG-order} language, the lexical items filling its open-class positions are sampled from a distribution. To assess whether this choice affects the results, we compare three distributions that differ in how closely they approximate the distributional properties of natural language. In the \textbf{uniform} setting, every item of a class is equally likely to be selected, so that all words occur with roughly the same frequency, unlike in any natural language. In the \textbf{Zipfian} setting, the $r$-th most frequent item of a class is sampled with probability proportional to $1/(r+\beta)^{\alpha}$, with $\alpha \approx 1$ and $\beta \approx 2.7$. This produces a few very frequent words and a long tail of rare ones, approximating word frequencies in human languages \citep{zipf1936, mandelbrot1953informational, Piantadosi2014ZipfsWF}. Both settings, however, draw each word independently of the others, whereas in natural language syntactic and semantic relations make some words co-occur more often than chance \citep{church1990word}. The \textbf{log-linear} setting of \citet{ri-tsuruoka-2022-pretraining} captures such dependencies. Each word is assigned a random vector and each sentence a random topic vector, and words are sampled according to their similarity to the topic, so that words within the same sentence tend to be related, much like words sharing a topic in natural text.

\begin{table}[t]
\centering
\footnotesize
\setlength{\tabcolsep}{2.4pt}
\begin{tabular}{@{}lccccccccc@{}}
\toprule
\textbf{Lg.} & \textbf{SV} & \textbf{OV} & \textbf{Comp} & \textbf{PP} & \textbf{Adj} & \textbf{Rel} & \textbf{Case} & \textbf{\shortstack{VP\_\\Comp}} & \textbf{Vector} \\
\midrule
arb & 1 & 1 & 1 & 1 & 1 & 1$^{g}$ & 0 & 1 & \texttt{11111101} \\
eus & 0 & 0 & 0/1$^{\dagger}$ & 0 & 1 & 0 & 0$^{m}$ & 0 & \texttt{00*01000} \\
zho & 0 & 1 & 0/1$^{\dagger}$ & 0$^{f}$ & 0 & 0 & 0$^{f}$ & 1 & \texttt{01*00001} \\
dan & 0 & 1 & 1 & 1 & 0 & 1 & 0 & 1 & \texttt{01110101} \\
nld & 0 & 1$^{g}$ & 1 & 1 & 0 & 1 & 0$^{g}$ & 1 & \texttt{01110101} \\
eng & 0 & 1 & 1 & 1 & 0 & 1 & 0$^{g}$ & 1 & \texttt{01110101} \\
heb & 0 & 1 & 1 & 1 & 1 & 1 & 0$^{g}$ & 1 & \texttt{01111101} \\
hin & 0 & 0 & 1 & 0 & 0 & 0$^{g}$ & 0 & 1 & \texttt{00100001} \\
isl & 0 & 1 & 1 & 1 & 0 & 1 & 0 & 1 & \texttt{01110101} \\
ind & 0 & 1 & 1 & 1 & 1 & 1 & 1$^{f}$ & 1 & \texttt{01111111} \\
ita & 0$^{g}$ & 1 & 1 & 1 & 1 & 1 & 0$^{g}$ & 1 & \texttt{01111101} \\
jpn & 0 & 0 & 0 & 0 & 0 & 0 & 0$^{m}$ & 0 & \texttt{00000000} \\
nor & 0 & 1 & 1 & 1 & 0 & 1 & 0 & 1 & \texttt{01110101} \\
rus & 0 & 1 & 1 & 1 & 0 & 1 & 0 & 1 & \texttt{01110101} \\
swa & 0 & 1 & 1 & 1 & 1 & 1 & 1$^{g}$ & 1 & \texttt{01111111} \\
swe & 0 & 1 & 1 & 1 & 0 & 1 & 0$^{g}$ & 1 & \texttt{01110101} \\
tam & 0 & 0 & 0 & 0 & 0 & 0 & 0 & 0 & \texttt{00000000} \\
tur & 0 & 0 & 1 & 0 & 0 & 0 & 0 & 0 & \texttt{00100000} \\
urd & 0 & 0 & 1 & 0 & 0 & 0$^{g}$ & 0$^{g}$ & 1 & \texttt{00100001} \\
\bottomrule
\end{tabular}
\caption{Word-order switches for each language (0: dependent before head, 1: dependent after head). Values inferred from related languages are marked by the level used: $^{g}$genus, $^{f}$family, $^{m}$macroarea. $^{\dagger}$No preferred order: both variants are used, and results are averaged. In the vector, * stands for both values.}
\label{tab:switches}
\end{table}

\section{Hyperparameters and Training Details}
\label{app:hyperparameters}

We adopt the training and optimization hyperparameters used by \citet{hu-etal-2025-circuits}, with the exception of the sequence length, which we set to 512 tokens to match our model architecture, as detailed in Table~\ref{tab:hyperparameters}. We warm up the learning rate both during pre-pretraining and pretraining, and the hyperparameters in Table~\ref{tab:hyperparameters} hold for both phases. That is, even though we pre-pretrain for only 500 steps, we still keep the learning rate warmup at 1,000 steps. 

As mentioned in Section~\ref{sec:experimental}, the choice of 500 pre-pretraining steps follows \citet{hu-etal-2025-circuits}, who pre-pretrain for up to 4,000 steps and initialize the model from checkpoints at 500, 1,000, 2,000, and 4,000 steps, finding the best results with the 500 step checkpoint. Since our setup and scale differ from theirs, we first repeated this comparison for a subset of languages, pre-pretraining for up to 4,000 steps and initializing from all four checkpoints. The 500-step checkpoint again gave the best results, so we adopted it for all pre-pretraining materials. The weights at this checkpoint thus provide the initialization from which natural language pretraining starts, for both model sizes, and the 39M and 124M models respond differently to pre-pretraining (Section~\ref{sec:results}). We therefore look at whether they also differ in how well they fit \texttt{k-Shuffle Dyck} at this checkpoint, as reflected in their training loss. At step 500, where natural language pretraining begins, the 124M models reach a lower training loss than the 39M models in all languages (for English, about 3.8 vs.\ 4.0), a small gap, but larger than the variation across seeds. The larger models thus model better the pre-pretraining data.

During pre-pretraining, every batch consists of contiguous 512-token chunks, so that at step 500 all conditions (\texttt{k-Shuffle Dyck}, the \texttt{MP-STRUCT} variants, \texttt{PCFG-order}, and in-domain data) have seen exactly the same number of tokens. During pretraining, instead, sentences are not concatenated into 512-token chunks. Each line of the dataset forms its own sequence and is padded to 512 tokens where needed. As a consequence, the number of training steps needed to complete 10 epochs varies across languages, depending on their average sentence length. This does not affect our conclusions, since all comparisons are made within each language, between the baseline and each pre-pretraining condition, which are trained on the same data for the same number of steps.

\begin{table}[h]
\centering
\begin{tabular}{ll}
\toprule
\textbf{Hyperparameter} & \textbf{Value} \\
\midrule
\multicolumn{2}{l}{\textit{Training Configuration}} \\
\midrule
Batch size & 16 \\
Gradient accumulation & 2 \\
Effective bsz & 32 \\
Sequence length & 512 tokens \\
Learning rate & $5{\times}10^{-4}$ \\
LR schedule & Cosine w/ warmup \\
Min. LR & $5{\times}10^{-5}$ \\
Warmup Steps & 1000 \\
Weight Decay & 0.1 \\
Gradient Clipping & 1.0 \\
\midrule
\multicolumn{2}{l}{\textit{Optimization}} \\
\midrule
Optimizer & AdamW \\
$\beta_1, \beta_2$ & 0.9, 0.999 \\
$\epsilon$ & 1e-6 \\
Mixed Precision & bf16 \\
\bottomrule
\end{tabular}
\caption{Training and optimization hyperparameters, adopted from \citet{hu-etal-2025-circuits} with sequence length adjusted to 512 tokens to match our model architecture.}
\label{tab:hyperparameters}
\end{table}

\section{Full Results and Additional Analyses}
\label{app:additional}

In this Section we present the full per-language tables for all the tested experimental conditions, together with additional plots that complement the plots in the main text.

\subsection{RQ1}
\label{app:rq1}
\begin{figure}[t]
\centering
\captionsetup{font=footnotesize}
\includegraphics[width=0.94\columnwidth]{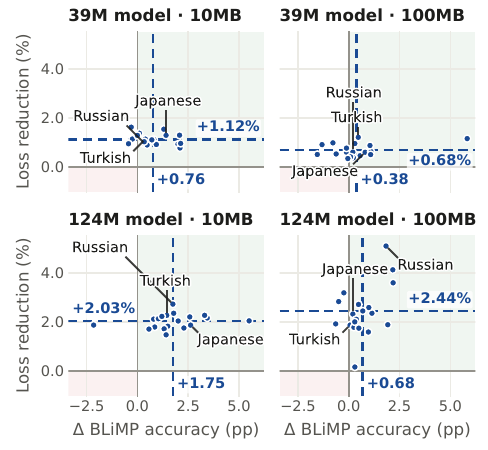}
\caption{In-domain pre-pretraining across model sizes (rows) and data sizes (columns). Each dot is a language (mean of 3 seeds). \textit{y}: loss reduction relative to the baseline. \textit{x}: change in BLiMP accuracy. Green region: improvement on both. Dashed lines: means across languages.}
\label{fig:rq1_id_matrix}
\end{figure}

Tables~\ref{tab:main_comparison_39m} and~\ref{tab:main_comparison_124m} report, for every target natural language, the loss reduction and the change in accuracy on the language-specific BLiMP benchmark and on MultiBLiMP, for both \texttt{k-Shuffle Dyck} and in-domain pre-pretraining. Figure~\ref{fig:rq1_id_matrix} shows the in-domain results in the same format as Figure~\ref{fig:rq1_matrix}. As discussed in Section~\ref{sec:rq1}, in-domain pre-pretraining lowers the final loss for every language and configuration, with larger reductions for the 124M model, and outperforms \texttt{k-Shuffle Dyck} in nearly all cases, which we attribute to the amount of unseen text it adds to our small corpora.

On MultiBLiMP, which targets subject-verb agreement, changes after \texttt{k-Shuffle Dyck} are small and vary in sign across languages, whereas in-domain pre-pretraining shows a more stable pattern. For both model sizes, its gains are larger when the subsequent training uses 10MB than 100MB, on BLiMP and MultiBLiMP alike. This is expected, as its 500 steps add a sizable amount of unseen in-domain text, which represents a far larger share of the 10MB corpus than of the 100MB one and thus gives the model a greater advantage over its baseline.

\begin{table*}[!t]
\centering
\footnotesize
\setlength{\tabcolsep}{13pt}
\renewcommand{\arraystretch}{1.05}
\begin{tabular}{l cc cc cc}
\toprule
\multicolumn{7}{c}{\textbf{39M model\,/\,10MB data}} \\
\midrule
& \multicolumn{2}{c}{Loss red. (\%)} & \multicolumn{2}{c}{$\Delta$BLiMP (pp)} & \multicolumn{2}{c}{$\Delta$MultiBLiMP (pp)} \\
\cmidrule(lr){2-3} \cmidrule(lr){4-5} \cmidrule(lr){6-7}
Language & Dyck & ID & Dyck & ID & Dyck & ID \\
\midrule
Russian & \cellcolor[RGB]{239,241,244}0.1 & \cellcolor[RGB]{191,209,227}1.0 & \cellcolor[RGB]{232,237,242}+0.2{\tiny$\,\pm\,$0.3} & \cellcolor[RGB]{224,231,239}+0.4{\tiny$\,\pm\,$0.2} & \cellcolor[RGB]{246,245,245}$-$0.0{\tiny$\,\pm\,$0.4} & \cellcolor[RGB]{180,202,223}+1.0{\tiny$\,\pm\,$0.4} \\
Hebrew & \cellcolor[RGB]{231,236,241}0.3 & \cellcolor[RGB]{195,212,228}0.9 & \cellcolor[RGB]{204,109,121}$-$2.6{\tiny$\,\pm\,$1.8} & \cellcolor[RGB]{216,226,236}+0.5{\tiny$\,\pm\,$2.2} & \cellcolor[RGB]{204,218,232}+0.7{\tiny$\,\pm\,$2.0} & \cellcolor[RGB]{247,247,247}+0.0{\tiny$\,\pm\,$2.1} \\
Japanese & \cellcolor[RGB]{226,233,239}0.4 & \cellcolor[RGB]{171,196,220}1.3 & \cellcolor[RGB]{154,184,214}+1.4{\tiny$\,\pm\,$0.3} & \cellcolor[RGB]{154,184,214}+1.4{\tiny$\,\pm\,$0.2} &  &  \\
Dutch & \cellcolor[RGB]{240,242,245}0.1 & \cellcolor[RGB]{181,203,224}1.1 & \cellcolor[RGB]{217,227,236}+0.5{\tiny$\,\pm\,$0.2} & \cellcolor[RGB]{194,211,228}+0.8{\tiny$\,\pm\,$0.7} & \cellcolor[RGB]{233,238,242}+0.2{\tiny$\,\pm\,$1.1} & \cellcolor[RGB]{175,198,221}+1.1{\tiny$\,\pm\,$0.5} \\
Tamil & \cellcolor[RGB]{216,226,236}0.5 & \cellcolor[RGB]{182,203,224}1.1 & \cellcolor[RGB]{200,215,230}+0.7{\tiny$\,\pm\,$1.2} & \cellcolor[RGB]{200,215,230}+0.7{\tiny$\,\pm\,$1.5} & \cellcolor[RGB]{197,213,229}+0.8{\tiny$\,\pm\,$0.5} & \cellcolor[RGB]{204,109,121}$-$2.2{\tiny$\,\pm\,$1.9} \\
Basque & \cellcolor[RGB]{240,242,245}0.1 & \cellcolor[RGB]{202,216,231}0.8 & \cellcolor[RGB]{206,219,232}+0.6{\tiny$\,\pm\,$4.4} & \cellcolor[RGB]{114,157,200}+2.1{\tiny$\,\pm\,$4.0} & \cellcolor[RGB]{185,205,225}+1.0{\tiny$\,\pm\,$0.8} & \cellcolor[RGB]{145,178,211}+1.6{\tiny$\,\pm\,$1.5} \\
English & \cellcolor[RGB]{233,238,242}0.2 & \cellcolor[RGB]{166,192,219}1.4 & \cellcolor[RGB]{226,179,185}$-$1.0{\tiny$\,\pm\,$0.2} & \cellcolor[RGB]{241,243,245}+0.1{\tiny$\,\pm\,$1.0} & \cellcolor[RGB]{114,157,200}+2.1{\tiny$\,\pm\,$1.8} & \cellcolor[RGB]{230,236,241}+0.3{\tiny$\,\pm\,$0.9} \\
Hindi & \cellcolor[RGB]{245,246,246}0.0 & \cellcolor[RGB]{180,202,223}1.1 & \cellcolor[RGB]{203,217,231}+0.7{\tiny$\,\pm\,$1.1} & \cellcolor[RGB]{242,231,232}$-$0.2{\tiny$\,\pm\,$0.6} & \cellcolor[RGB]{241,243,245}+0.1{\tiny$\,\pm\,$0.2} & \cellcolor[RGB]{184,204,225}+1.0{\tiny$\,\pm\,$1.7} \\
Urdu & \cellcolor[RGB]{247,247,247}0.0 & \cellcolor[RGB]{187,206,226}1.0 & \cellcolor[RGB]{236,211,214}$-$0.5{\tiny$\,\pm\,$0.5} & \cellcolor[RGB]{225,232,239}+0.3{\tiny$\,\pm\,$0.2} & \cellcolor[RGB]{223,171,177}$-$1.2{\tiny$\,\pm\,$0.8} & \cellcolor[RGB]{220,229,237}+0.4{\tiny$\,\pm\,$0.4} \\
Arabic & \cellcolor[RGB]{227,234,240}0.3 & \cellcolor[RGB]{172,196,220}1.3 & \cellcolor[RGB]{229,189,194}$-$0.8{\tiny$\,\pm\,$0.2} & \cellcolor[RGB]{247,247,247}+0.0{\tiny$\,\pm\,$0.1} & \cellcolor[RGB]{143,177,210}+1.6{\tiny$\,\pm\,$1.3} & \cellcolor[RGB]{172,196,220}+1.2{\tiny$\,\pm\,$0.7} \\
Swedish & \cellcolor[RGB]{243,244,246}0.1 & \cellcolor[RGB]{191,209,227}1.0 & \cellcolor[RGB]{238,241,244}+0.1{\tiny$\,\pm\,$1.2} & \cellcolor[RGB]{114,157,200}+2.1{\tiny$\,\pm\,$1.0} & \cellcolor[RGB]{244,236,237}$-$0.2{\tiny$\,\pm\,$0.3} & \cellcolor[RGB]{247,247,247}+0.0{\tiny$\,\pm\,$0.5} \\
Italian & \cellcolor[RGB]{225,232,239}0.4 & \cellcolor[RGB]{193,211,228}0.9 & \cellcolor[RGB]{173,197,221}+1.1{\tiny$\,\pm\,$1.4} & \cellcolor[RGB]{186,205,225}+0.9{\tiny$\,\pm\,$1.2} & \cellcolor[RGB]{243,245,246}+0.1{\tiny$\,\pm\,$0.4} & \cellcolor[RGB]{168,194,219}+1.2{\tiny$\,\pm\,$0.7} \\
Indonesian & \cellcolor[RGB]{242,243,245}0.1 & \cellcolor[RGB]{192,210,227}0.9 & \cellcolor[RGB]{232,199,203}$-$0.7{\tiny$\,\pm\,$0.9} & \cellcolor[RGB]{238,217,220}$-$0.4{\tiny$\,\pm\,$1.2} &  &  \\
Swahili & \cellcolor[RGB]{244,238,238}$-$0.2 & \cellcolor[RGB]{171,196,220}1.3 & \cellcolor[RGB]{236,213,216}$-$0.5{\tiny$\,\pm\,$1.7} & \cellcolor[RGB]{114,157,200}+2.1{\tiny$\,\pm\,$2.8} &  &  \\
Norwegian & \cellcolor[RGB]{227,234,240}0.3 & \cellcolor[RGB]{157,186,215}1.5 & \cellcolor[RGB]{236,240,243}+0.2{\tiny$\,\pm\,$0.2} & \cellcolor[RGB]{161,189,217}+1.3{\tiny$\,\pm\,$0.1} &  &  \\
Icelandic & \cellcolor[RGB]{219,228,237}0.5 & \cellcolor[RGB]{193,210,228}0.9 & \cellcolor[RGB]{182,203,224}+1.0{\tiny$\,\pm\,$0.4} & \cellcolor[RGB]{115,158,200}+2.0{\tiny$\,\pm\,$0.3} & \cellcolor[RGB]{234,238,242}+0.2{\tiny$\,\pm\,$0.6} & \cellcolor[RGB]{174,198,221}+1.1{\tiny$\,\pm\,$0.4} \\
Chinese & \cellcolor[RGB]{244,245,246}0.0 & \cellcolor[RGB]{152,183,213}1.6 & \cellcolor[RGB]{238,217,219}$-$0.4{\tiny$\,\pm\,$1.6} & \cellcolor[RGB]{241,226,228}$-$0.3{\tiny$\,\pm\,$2.1} &  &  \\
Turkish & \cellcolor[RGB]{234,238,242}0.2 & \cellcolor[RGB]{181,202,224}1.1 & \cellcolor[RGB]{239,241,244}+0.1{\tiny$\,\pm\,$1.0} & \cellcolor[RGB]{221,230,238}+0.4{\tiny$\,\pm\,$0.5} & \cellcolor[RGB]{235,208,211}$-$0.6{\tiny$\,\pm\,$1.2} & \cellcolor[RGB]{114,157,200}+2.2{\tiny$\,\pm\,$0.7} \\
Danish & \cellcolor[RGB]{237,240,243}0.2 & \cellcolor[RGB]{191,209,227}1.0 & \cellcolor[RGB]{239,242,244}+0.1{\tiny$\,\pm\,$0.5} & \cellcolor[RGB]{229,235,241}+0.3{\tiny$\,\pm\,$0.3} & \cellcolor[RGB]{233,203,207}$-$0.7{\tiny$\,\pm\,$1.2} & \cellcolor[RGB]{206,114,126}$-$2.0{\tiny$\,\pm\,$2.0} \\
\midrule[\heavyrulewidth]
\multicolumn{7}{c}{\textbf{39M model\,/\,100MB data}} \\
\midrule
& \multicolumn{2}{c}{Loss red. (\%)} & \multicolumn{2}{c}{$\Delta$BLiMP (pp)} & \multicolumn{2}{c}{$\Delta$MultiBLiMP (pp)} \\
\cmidrule(lr){2-3} \cmidrule(lr){4-5} \cmidrule(lr){6-7}
Language & Dyck & ID & Dyck & ID & Dyck & ID \\
\midrule
Russian & \cellcolor[RGB]{246,244,244}0.0 & \cellcolor[RGB]{212,223,235}0.6 & \cellcolor[RGB]{242,244,245}+0.1{\tiny$\,\pm\,$0.1} & \cellcolor[RGB]{234,238,242}+0.2{\tiny$\,\pm\,$0.3} & \cellcolor[RGB]{241,226,228}$-$0.3{\tiny$\,\pm\,$0.4} & \cellcolor[RGB]{231,236,241}+0.2{\tiny$\,\pm\,$0.6} \\
Hebrew & \cellcolor[RGB]{243,244,245}0.1 & \cellcolor[RGB]{210,222,234}0.6 & \cellcolor[RGB]{221,229,238}+0.4{\tiny$\,\pm\,$0.7} & \cellcolor[RGB]{175,198,221}+1.1{\tiny$\,\pm\,$1.0} & \cellcolor[RGB]{220,228,237}+0.4{\tiny$\,\pm\,$0.8} & \cellcolor[RGB]{246,246,247}+0.0{\tiny$\,\pm\,$0.7} \\
Japanese & \cellcolor[RGB]{228,234,240}0.3 & \cellcolor[RGB]{212,223,235}0.6 & \cellcolor[RGB]{228,185,190}$-$0.9{\tiny$\,\pm\,$0.5} & \cellcolor[RGB]{194,211,228}+0.8{\tiny$\,\pm\,$0.9} &  &  \\
Dutch & \cellcolor[RGB]{233,238,242}0.2 & \cellcolor[RGB]{219,228,237}0.5 & \cellcolor[RGB]{226,233,240}+0.3{\tiny$\,\pm\,$0.5} & \cellcolor[RGB]{245,246,246}+0.0{\tiny$\,\pm\,$0.9} & \cellcolor[RGB]{240,223,225}$-$0.4{\tiny$\,\pm\,$0.4} & \cellcolor[RGB]{233,238,242}+0.2{\tiny$\,\pm\,$0.2} \\
Tamil & \cellcolor[RGB]{229,235,241}0.3 & \cellcolor[RGB]{189,207,226}1.0 & \cellcolor[RGB]{234,205,208}$-$0.6{\tiny$\,\pm\,$0.0} & \cellcolor[RGB]{242,232,234}$-$0.8{\tiny$\,\pm\,$0.6} & \cellcolor[RGB]{180,202,223}+1.0{\tiny$\,\pm\,$0.7} & \cellcolor[RGB]{188,207,226}+0.9{\tiny$\,\pm\,$0.2} \\
Basque & \cellcolor[RGB]{245,240,241}$-$0.1 & \cellcolor[RGB]{216,226,236}0.5 & \cellcolor[RGB]{230,191,196}$-$0.8{\tiny$\,\pm\,$1.4} & \cellcolor[RGB]{234,205,208}$-$0.6{\tiny$\,\pm\,$1.1} & \cellcolor[RGB]{229,190,195}$-$0.9{\tiny$\,\pm\,$0.8} & \cellcolor[RGB]{224,174,180}$-$1.1{\tiny$\,\pm\,$1.3} \\
English & \cellcolor[RGB]{235,239,243}0.2 & \cellcolor[RGB]{220,229,238}0.5 & \cellcolor[RGB]{211,223,234}+0.5{\tiny$\,\pm\,$1.2} & \cellcolor[RGB]{210,222,234}+0.6{\tiny$\,\pm\,$0.3} & \cellcolor[RGB]{235,210,213}$-$0.6{\tiny$\,\pm\,$0.8} & \cellcolor[RGB]{242,230,231}$-$0.3{\tiny$\,\pm\,$0.9} \\
Hindi & \cellcolor[RGB]{225,232,239}0.4 & \cellcolor[RGB]{217,227,237}0.5 & \cellcolor[RGB]{221,165,172}$-$1.2{\tiny$\,\pm\,$0.8} & \cellcolor[RGB]{214,140,149}$-$1.5{\tiny$\,\pm\,$0.9} & \cellcolor[RGB]{244,245,246}+0.0{\tiny$\,\pm\,$0.4} & \cellcolor[RGB]{244,238,239}$-$0.1{\tiny$\,\pm\,$0.6} \\
Urdu & \cellcolor[RGB]{225,232,239}0.4 & \cellcolor[RGB]{223,231,239}0.4 & \cellcolor[RGB]{241,243,245}+0.1{\tiny$\,\pm\,$0.2} & \cellcolor[RGB]{241,243,245}+0.1{\tiny$\,\pm\,$0.3} & \cellcolor[RGB]{235,239,243}+0.2{\tiny$\,\pm\,$0.4} & \cellcolor[RGB]{228,234,240}+0.3{\tiny$\,\pm\,$0.7} \\
Arabic & \cellcolor[RGB]{244,245,246}0.0 & \cellcolor[RGB]{196,212,229}0.9 & \cellcolor[RGB]{231,236,241}+0.2{\tiny$\,\pm\,$0.8} & \cellcolor[RGB]{178,200,223}+1.0{\tiny$\,\pm\,$0.5} & \cellcolor[RGB]{233,203,207}$-$0.7{\tiny$\,\pm\,$0.1} & \cellcolor[RGB]{240,225,227}$-$0.3{\tiny$\,\pm\,$0.4} \\
Swedish & \cellcolor[RGB]{246,246,246}0.0 & \cellcolor[RGB]{218,227,237}0.5 & \cellcolor[RGB]{157,186,215}+1.4{\tiny$\,\pm\,$1.0} & \cellcolor[RGB]{176,199,222}+1.1{\tiny$\,\pm\,$0.7} & \cellcolor[RGB]{236,240,243}+0.2{\tiny$\,\pm\,$0.3} & \cellcolor[RGB]{236,240,243}+0.2{\tiny$\,\pm\,$0.3} \\
Italian & \cellcolor[RGB]{239,242,244}0.1 & \cellcolor[RGB]{227,234,240}0.3 & \cellcolor[RGB]{227,184,190}$-$0.9{\tiny$\,\pm\,$1.3} & \cellcolor[RGB]{246,244,244}$-$0.0{\tiny$\,\pm\,$0.5} & \cellcolor[RGB]{221,230,238}+0.4{\tiny$\,\pm\,$0.9} & \cellcolor[RGB]{246,244,244}$-$0.0{\tiny$\,\pm\,$0.6} \\
Indonesian & \cellcolor[RGB]{242,244,245}0.1 & \cellcolor[RGB]{194,211,228}0.9 & \cellcolor[RGB]{114,157,200}+2.0{\tiny$\,\pm\,$3.1} & \cellcolor[RGB]{219,157,165}$-$1.3{\tiny$\,\pm\,$1.9} &  &  \\
Swahili & \cellcolor[RGB]{247,247,247}0.0 & \cellcolor[RGB]{179,201,223}1.2 & \cellcolor[RGB]{204,109,121}$-$2.6{\tiny$\,\pm\,$3.5} & \cellcolor[RGB]{114,157,200}+5.8{\tiny$\,\pm\,$1.3} &  &  \\
Norwegian & \cellcolor[RGB]{245,245,246}0.0 & \cellcolor[RGB]{191,209,227}1.0 & \cellcolor[RGB]{227,233,240}+0.3{\tiny$\,\pm\,$0.4} & \cellcolor[RGB]{227,234,240}+0.3{\tiny$\,\pm\,$0.7} &  &  \\
Icelandic & \cellcolor[RGB]{238,241,244}0.2 & \cellcolor[RGB]{225,232,239}0.4 & \cellcolor[RGB]{225,232,239}+0.3{\tiny$\,\pm\,$1.0} & \cellcolor[RGB]{232,237,242}+0.2{\tiny$\,\pm\,$0.6} & \cellcolor[RGB]{242,243,245}+0.1{\tiny$\,\pm\,$0.1} & \cellcolor[RGB]{246,242,243}$-$0.1{\tiny$\,\pm\,$0.1} \\
Chinese & \cellcolor[RGB]{241,243,245}0.1 & \cellcolor[RGB]{202,217,231}0.8 & \cellcolor[RGB]{238,217,220}$-$0.4{\tiny$\,\pm\,$0.7} & \cellcolor[RGB]{245,239,240}$-$0.1{\tiny$\,\pm\,$0.7} &  &  \\
Turkish & \cellcolor[RGB]{240,242,244}0.1 & \cellcolor[RGB]{176,199,222}1.2 & \cellcolor[RGB]{239,242,244}+0.1{\tiny$\,\pm\,$0.2} & \cellcolor[RGB]{216,226,236}+0.5{\tiny$\,\pm\,$0.1} & \cellcolor[RGB]{211,223,234}+0.6{\tiny$\,\pm\,$1.2} & \cellcolor[RGB]{114,157,200}+2.3{\tiny$\,\pm\,$0.5} \\
Danish & \cellcolor[RGB]{238,241,244}0.2 & \cellcolor[RGB]{212,223,235}0.6 & \cellcolor[RGB]{243,233,234}$-$0.2{\tiny$\,\pm\,$0.1} & \cellcolor[RGB]{245,239,240}$-$0.1{\tiny$\,\pm\,$0.2} & \cellcolor[RGB]{204,218,232}+0.7{\tiny$\,\pm\,$1.2} & \cellcolor[RGB]{204,218,232}+0.7{\tiny$\,\pm\,$1.2} \\
\bottomrule
\end{tabular}
\caption{Results for the \textbf{39M model} trained on 10MB (top) and 100MB (bottom) with \texttt{k-Shuffle Dyck} (Dyck) and in-domain (ID) pre-pretraining, relative to the baseline. Loss red.: loss reduction (Eq.~\ref{eq:lr}). $\Delta$: change in accuracy (pp), mean $\pm$ std over three seeds. MultiBLiMP: subject-verb agreement. Languages ordered by Dyck loss reduction with the 124M model on 100MB. Blank: not covered by MultiBLiMP.}
\label{tab:main_comparison_39m}
\end{table*}

\begin{table*}[!t]
\centering
\footnotesize
\setlength{\tabcolsep}{13pt}
\renewcommand{\arraystretch}{1.05}
\begin{tabular}{l cc cc cc}
\toprule
\multicolumn{7}{c}{\textbf{124M model\,/\,10MB data} (size-mismatched)} \\
\midrule
& \multicolumn{2}{c}{Loss red. (\%)} & \multicolumn{2}{c}{$\Delta$BLiMP (pp)} & \multicolumn{2}{c}{$\Delta$MultiBLiMP (pp)} \\
\cmidrule(lr){2-3} \cmidrule(lr){4-5} \cmidrule(lr){6-7}
Language & Dyck & ID & Dyck & ID & Dyck & ID \\
\midrule
Russian & \cellcolor[RGB]{247,246,246}0.0 & \cellcolor[RGB]{114,157,200}2.7 & \cellcolor[RGB]{241,243,245}+0.1{\tiny$\,\pm\,$0.3} & \cellcolor[RGB]{135,171,207}+1.7{\tiny$\,\pm\,$0.3} & \cellcolor[RGB]{233,237,242}+0.2{\tiny$\,\pm\,$0.5} & \cellcolor[RGB]{114,157,200}+2.1{\tiny$\,\pm\,$0.7} \\
Hebrew & \cellcolor[RGB]{246,245,246}0.0 & \cellcolor[RGB]{137,173,208}1.9 & \cellcolor[RGB]{205,113,125}$-$2.0{\tiny$\,\pm\,$4.7} & \cellcolor[RGB]{204,109,121}$-$2.2{\tiny$\,\pm\,$1.2} & \cellcolor[RGB]{241,229,231}$-$0.3{\tiny$\,\pm\,$0.7} & \cellcolor[RGB]{188,207,226}+0.9{\tiny$\,\pm\,$0.9} \\
Japanese & \cellcolor[RGB]{234,238,243}0.2 & \cellcolor[RGB]{138,173,208}1.9 & \cellcolor[RGB]{208,221,233}+0.6{\tiny$\,\pm\,$0.9} & \cellcolor[RGB]{114,157,200}+2.6{\tiny$\,\pm\,$1.4} &  &  \\
Dutch & \cellcolor[RGB]{246,242,243}$-$0.1 & \cellcolor[RGB]{114,157,200}2.4 & \cellcolor[RGB]{221,230,238}+0.4{\tiny$\,\pm\,$0.9} & \cellcolor[RGB]{133,170,207}+1.8{\tiny$\,\pm\,$0.7} & \cellcolor[RGB]{212,223,235}+0.5{\tiny$\,\pm\,$0.5} & \cellcolor[RGB]{114,157,200}+2.3{\tiny$\,\pm\,$0.6} \\
Tamil & \cellcolor[RGB]{230,235,241}0.3 & \cellcolor[RGB]{147,179,212}1.7 & \cellcolor[RGB]{222,167,174}$-$1.2{\tiny$\,\pm\,$0.7} & \cellcolor[RGB]{211,222,234}+0.6{\tiny$\,\pm\,$1.1} & \cellcolor[RGB]{186,205,225}+1.0{\tiny$\,\pm\,$1.9} & \cellcolor[RGB]{204,109,121}$-$3.4{\tiny$\,\pm\,$1.5} \\
Basque & \cellcolor[RGB]{242,244,245}0.1 & \cellcolor[RGB]{127,166,205}2.0 & \cellcolor[RGB]{204,109,121}$-$3.0{\tiny$\,\pm\,$2.0} & \cellcolor[RGB]{114,157,200}+5.5{\tiny$\,\pm\,$2.0} & \cellcolor[RGB]{247,247,247}$-$0.0{\tiny$\,\pm\,$1.3} & \cellcolor[RGB]{247,247,247}$-$0.0{\tiny$\,\pm\,$0.7} \\
English & \cellcolor[RGB]{243,234,235}$-$0.2 & \cellcolor[RGB]{123,163,203}2.1 & \cellcolor[RGB]{235,210,213}$-$0.6{\tiny$\,\pm\,$0.6} & \cellcolor[RGB]{196,212,229}+0.8{\tiny$\,\pm\,$0.7} & \cellcolor[RGB]{225,232,239}+0.3{\tiny$\,\pm\,$1.5} & \cellcolor[RGB]{114,157,200}+2.2{\tiny$\,\pm\,$0.3} \\
Hindi & \cellcolor[RGB]{241,227,229}$-$0.3 & \cellcolor[RGB]{140,175,209}1.8 & \cellcolor[RGB]{228,234,240}+0.3{\tiny$\,\pm\,$0.8} & \cellcolor[RGB]{151,182,213}+1.5{\tiny$\,\pm\,$2.5} & \cellcolor[RGB]{241,229,230}$-$0.3{\tiny$\,\pm\,$0.4} & \cellcolor[RGB]{114,157,200}+2.3{\tiny$\,\pm\,$0.9} \\
Urdu & \cellcolor[RGB]{244,238,239}$-$0.1 & \cellcolor[RGB]{128,166,205}2.0 & \cellcolor[RGB]{246,245,245}$-$0.0{\tiny$\,\pm\,$0.4} & \cellcolor[RGB]{118,160,202}+2.0{\tiny$\,\pm\,$0.5} & \cellcolor[RGB]{246,243,243}$-$0.1{\tiny$\,\pm\,$0.5} & \cellcolor[RGB]{197,213,229}+0.8{\tiny$\,\pm\,$1.0} \\
Arabic & \cellcolor[RGB]{232,237,242}0.3 & \cellcolor[RGB]{118,160,201}2.2 & \cellcolor[RGB]{244,245,246}+0.0{\tiny$\,\pm\,$0.3} & \cellcolor[RGB]{114,157,200}+2.6{\tiny$\,\pm\,$1.0} & \cellcolor[RGB]{235,209,212}$-$0.6{\tiny$\,\pm\,$0.8} & \cellcolor[RGB]{156,185,215}+1.4{\tiny$\,\pm\,$0.4} \\
Swedish & \cellcolor[RGB]{245,240,241}$-$0.1 & \cellcolor[RGB]{120,161,202}2.2 & \cellcolor[RGB]{237,215,217}$-$0.5{\tiny$\,\pm\,$1.1} & \cellcolor[RGB]{114,157,200}+3.4{\tiny$\,\pm\,$0.3} & \cellcolor[RGB]{226,233,240}+0.3{\tiny$\,\pm\,$0.3} & \cellcolor[RGB]{215,225,236}+0.5{\tiny$\,\pm\,$0.0} \\
Italian & \cellcolor[RGB]{246,245,245}0.0 & \cellcolor[RGB]{142,176,210}1.8 & \cellcolor[RGB]{219,156,164}$-$1.4{\tiny$\,\pm\,$0.1} & \cellcolor[RGB]{192,210,228}+0.9{\tiny$\,\pm\,$2.3} & \cellcolor[RGB]{232,199,203}$-$0.7{\tiny$\,\pm\,$0.5} & \cellcolor[RGB]{117,159,201}+2.0{\tiny$\,\pm\,$0.2} \\
Indonesian & \cellcolor[RGB]{245,242,242}$-$0.1 & \cellcolor[RGB]{147,179,211}1.7 & \cellcolor[RGB]{211,130,140}$-$1.8{\tiny$\,\pm\,$3.1} & \cellcolor[RGB]{163,190,217}+1.3{\tiny$\,\pm\,$3.0} &  &  \\
Swahili & \cellcolor[RGB]{243,245,246}0.1 & \cellcolor[RGB]{144,178,211}1.8 & \cellcolor[RGB]{142,176,210}+1.6{\tiny$\,\pm\,$1.1} & \cellcolor[RGB]{114,157,200}+2.3{\tiny$\,\pm\,$0.4} &  &  \\
Norwegian & \cellcolor[RGB]{232,237,242}0.3 & \cellcolor[RGB]{161,189,217}1.5 & \cellcolor[RGB]{233,237,242}+0.2{\tiny$\,\pm\,$0.2} & \cellcolor[RGB]{156,186,215}+1.4{\tiny$\,\pm\,$0.2} &  &  \\
Icelandic & \cellcolor[RGB]{241,243,245}0.1 & \cellcolor[RGB]{117,159,201}2.2 & \cellcolor[RGB]{206,114,126}$-$2.0{\tiny$\,\pm\,$1.7} & \cellcolor[RGB]{170,195,220}+1.2{\tiny$\,\pm\,$1.5} & \cellcolor[RGB]{204,218,232}+0.7{\tiny$\,\pm\,$0.1} & \cellcolor[RGB]{135,171,207}+1.7{\tiny$\,\pm\,$0.8} \\
Chinese & \cellcolor[RGB]{222,230,238}0.4 & \cellcolor[RGB]{114,157,200}2.3 & \cellcolor[RGB]{172,196,220}+1.2{\tiny$\,\pm\,$1.9} & \cellcolor[RGB]{114,157,200}+3.3{\tiny$\,\pm\,$0.3} &  &  \\
Turkish & \cellcolor[RGB]{237,240,243}0.2 & \cellcolor[RGB]{114,157,200}2.3 & \cellcolor[RGB]{241,228,230}$-$0.3{\tiny$\,\pm\,$1.2} & \cellcolor[RGB]{154,184,214}+1.4{\tiny$\,\pm\,$1.4} & \cellcolor[RGB]{204,218,232}+0.7{\tiny$\,\pm\,$0.7} & \cellcolor[RGB]{129,167,205}+1.8{\tiny$\,\pm\,$1.6} \\
Danish & \cellcolor[RGB]{245,242,242}$-$0.1 & \cellcolor[RGB]{122,163,203}2.1 & \cellcolor[RGB]{246,247,247}+0.0{\tiny$\,\pm\,$0.3} & \cellcolor[RGB]{181,202,224}+1.0{\tiny$\,\pm\,$0.4} & \cellcolor[RGB]{162,189,217}+1.3{\tiny$\,\pm\,$2.3} & \cellcolor[RGB]{114,157,200}+2.7{\tiny$\,\pm\,$3.1} \\
\midrule[\heavyrulewidth]
\multicolumn{7}{c}{\textbf{124M model\,/\,100MB data} (size-matched)} \\
\midrule
& \multicolumn{2}{c}{Loss red. (\%)} & \multicolumn{2}{c}{$\Delta$BLiMP (pp)} & \multicolumn{2}{c}{$\Delta$MultiBLiMP (pp)} \\
\cmidrule(lr){2-3} \cmidrule(lr){4-5} \cmidrule(lr){6-7}
Language & Dyck & ID & Dyck & ID & Dyck & ID \\
\midrule
Russian & \cellcolor[RGB]{114,157,200}4.7 & \cellcolor[RGB]{114,157,200}5.1 & \cellcolor[RGB]{128,167,205}+1.9{\tiny$\,\pm\,$0.4} & \cellcolor[RGB]{129,167,205}+1.8{\tiny$\,\pm\,$0.9} & \cellcolor[RGB]{114,157,200}+2.4{\tiny$\,\pm\,$1.1} & \cellcolor[RGB]{114,157,200}+2.6{\tiny$\,\pm\,$1.3} \\
Hebrew & \cellcolor[RGB]{114,157,200}2.4 & \cellcolor[RGB]{114,157,200}3.2 & \cellcolor[RGB]{237,240,243}+0.2{\tiny$\,\pm\,$2.1} & \cellcolor[RGB]{242,231,232}$-$0.2{\tiny$\,\pm\,$0.1} & \cellcolor[RGB]{127,166,205}+1.9{\tiny$\,\pm\,$1.2} & \cellcolor[RGB]{144,177,210}+1.6{\tiny$\,\pm\,$1.0} \\
Japanese & \cellcolor[RGB]{116,158,201}2.2 & \cellcolor[RGB]{114,157,200}2.3 & \cellcolor[RGB]{124,164,204}+1.9{\tiny$\,\pm\,$0.5} & \cellcolor[RGB]{234,238,242}+0.2{\tiny$\,\pm\,$1.6} &  &  \\
Dutch & \cellcolor[RGB]{124,164,204}2.1 & \cellcolor[RGB]{114,157,200}4.1 & \cellcolor[RGB]{246,245,245}$-$0.0{\tiny$\,\pm\,$0.3} & \cellcolor[RGB]{114,157,200}+2.2{\tiny$\,\pm\,$0.7} & \cellcolor[RGB]{211,223,234}+0.6{\tiny$\,\pm\,$0.9} & \cellcolor[RGB]{163,190,217}+1.3{\tiny$\,\pm\,$1.1} \\
Tamil & \cellcolor[RGB]{145,178,211}1.8 & \cellcolor[RGB]{114,157,200}2.8 & \cellcolor[RGB]{232,200,204}$-$0.7{\tiny$\,\pm\,$3.0} & \cellcolor[RGB]{237,214,217}$-$0.5{\tiny$\,\pm\,$2.9} & \cellcolor[RGB]{158,187,215}+1.4{\tiny$\,\pm\,$1.7} & \cellcolor[RGB]{114,157,200}+2.2{\tiny$\,\pm\,$0.7} \\
Basque & \cellcolor[RGB]{147,180,212}1.7 & \cellcolor[RGB]{114,157,200}3.6 & \cellcolor[RGB]{205,218,232}+0.7{\tiny$\,\pm\,$2.4} & \cellcolor[RGB]{114,157,200}+2.2{\tiny$\,\pm\,$2.3} & \cellcolor[RGB]{244,239,240}$-$0.1{\tiny$\,\pm\,$2.4} & \cellcolor[RGB]{214,142,151}$-$1.6{\tiny$\,\pm\,$2.2} \\
English & \cellcolor[RGB]{196,213,229}0.9 & \cellcolor[RGB]{114,157,200}2.4 & \cellcolor[RGB]{221,229,238}+0.4{\tiny$\,\pm\,$0.8} & \cellcolor[RGB]{174,198,221}+1.1{\tiny$\,\pm\,$0.6} & \cellcolor[RGB]{238,218,221}$-$0.4{\tiny$\,\pm\,$1.2} & \cellcolor[RGB]{243,236,237}$-$0.2{\tiny$\,\pm\,$0.7} \\
Hindi & \cellcolor[RGB]{199,215,230}0.8 & \cellcolor[RGB]{124,163,203}2.1 & \cellcolor[RGB]{240,226,228}$-$0.3{\tiny$\,\pm\,$1.6} & \cellcolor[RGB]{223,231,239}+0.4{\tiny$\,\pm\,$1.8} & \cellcolor[RGB]{238,241,244}+0.1{\tiny$\,\pm\,$0.1} & \cellcolor[RGB]{228,234,240}+0.3{\tiny$\,\pm\,$0.1} \\
Urdu & \cellcolor[RGB]{202,216,231}0.8 & \cellcolor[RGB]{114,157,200}2.7 & \cellcolor[RGB]{238,241,244}+0.1{\tiny$\,\pm\,$0.1} & \cellcolor[RGB]{216,226,236}+0.5{\tiny$\,\pm\,$0.1} & \cellcolor[RGB]{235,239,243}+0.2{\tiny$\,\pm\,$0.7} & \cellcolor[RGB]{228,234,240}+0.3{\tiny$\,\pm\,$0.8} \\
Arabic & \cellcolor[RGB]{212,223,235}0.6 & \cellcolor[RGB]{114,157,200}2.5 & \cellcolor[RGB]{246,243,243}$-$0.1{\tiny$\,\pm\,$0.3} & \cellcolor[RGB]{203,217,231}+0.7{\tiny$\,\pm\,$0.5} & \cellcolor[RGB]{229,235,241}+0.3{\tiny$\,\pm\,$0.2} & \cellcolor[RGB]{180,202,223}+1.0{\tiny$\,\pm\,$1.5} \\
Swedish & \cellcolor[RGB]{213,224,235}0.6 & \cellcolor[RGB]{130,168,206}2.0 & \cellcolor[RGB]{235,239,243}+0.2{\tiny$\,\pm\,$1.6} & \cellcolor[RGB]{228,234,240}+0.3{\tiny$\,\pm\,$0.8} & \cellcolor[RGB]{247,247,247}+0.0{\tiny$\,\pm\,$0.0} & \cellcolor[RGB]{247,247,247}+0.0{\tiny$\,\pm\,$0.0} \\
Italian & \cellcolor[RGB]{220,229,238}0.5 & \cellcolor[RGB]{135,171,207}1.9 & \cellcolor[RGB]{227,184,189}$-$1.0{\tiny$\,\pm\,$2.3} & \cellcolor[RGB]{234,204,208}$-$0.6{\tiny$\,\pm\,$1.2} & \cellcolor[RGB]{229,234,240}+0.3{\tiny$\,\pm\,$0.3} & \cellcolor[RGB]{160,188,216}+1.4{\tiny$\,\pm\,$0.2} \\
Indonesian & \cellcolor[RGB]{221,229,238}0.4 & \cellcolor[RGB]{154,184,214}1.6 & \cellcolor[RGB]{219,228,237}+0.4{\tiny$\,\pm\,$3.9} & \cellcolor[RGB]{185,205,225}+1.0{\tiny$\,\pm\,$1.4} &  &  \\
Swahili & \cellcolor[RGB]{223,231,239}0.4 & \cellcolor[RGB]{145,178,211}1.7 & \cellcolor[RGB]{226,233,239}+0.3{\tiny$\,\pm\,$0.7} & \cellcolor[RGB]{215,225,236}+0.5{\tiny$\,\pm\,$1.6} &  &  \\
Norwegian & \cellcolor[RGB]{224,232,239}0.4 & \cellcolor[RGB]{238,241,244}0.2 & \cellcolor[RGB]{233,238,242}+0.2{\tiny$\,\pm\,$0.1} & \cellcolor[RGB]{228,234,240}+0.3{\tiny$\,\pm\,$0.1} &  &  \\
Icelandic & \cellcolor[RGB]{231,236,241}0.3 & \cellcolor[RGB]{137,172,208}1.9 & \cellcolor[RGB]{237,240,244}+0.2{\tiny$\,\pm\,$2.2} & \cellcolor[RGB]{124,164,203}+1.9{\tiny$\,\pm\,$0.3} & \cellcolor[RGB]{242,243,245}+0.1{\tiny$\,\pm\,$0.3} & \cellcolor[RGB]{193,210,228}+0.8{\tiny$\,\pm\,$0.4} \\
Chinese & \cellcolor[RGB]{237,240,243}0.2 & \cellcolor[RGB]{114,157,200}2.6 & \cellcolor[RGB]{220,229,238}+0.4{\tiny$\,\pm\,$1.2} & \cellcolor[RGB]{184,204,225}+1.0{\tiny$\,\pm\,$2.0} &  &  \\
Turkish & \cellcolor[RGB]{243,244,246}0.1 & \cellcolor[RGB]{137,173,208}1.9 & \cellcolor[RGB]{222,167,174}$-$1.2{\tiny$\,\pm\,$0.5} & \cellcolor[RGB]{243,244,245}+0.1{\tiny$\,\pm\,$0.1} & \cellcolor[RGB]{234,205,209}$-$0.6{\tiny$\,\pm\,$0.8} & \cellcolor[RGB]{125,164,204}+1.9{\tiny$\,\pm\,$0.3} \\
Danish & \cellcolor[RGB]{244,245,246}0.1 & \cellcolor[RGB]{143,176,210}1.8 & \cellcolor[RGB]{241,243,245}+0.1{\tiny$\,\pm\,$0.3} & \cellcolor[RGB]{231,236,241}+0.3{\tiny$\,\pm\,$0.1} & \cellcolor[RGB]{247,247,247}+0.0{\tiny$\,\pm\,$0.0} & \cellcolor[RGB]{247,247,247}+0.0{\tiny$\,\pm\,$0.0} \\
\bottomrule
\end{tabular}
\caption{Results for the \textbf{124M model} trained on 10MB (top) and 100MB (bottom). Columns as in Table~\ref{tab:main_comparison_39m}.}
\label{tab:main_comparison_124m}
\end{table*}

\begin{table*}[!t]
\centering
\footnotesize
\setlength{\tabcolsep}{4pt}
\renewcommand{\arraystretch}{1.05}
\begin{tabular}{l ccc}
\toprule
\multicolumn{4}{c}{\textbf{MP-STRUCT}} \\
\midrule
Language & Loss red. (\%) & $\Delta$BLiMP (pp) & $\Delta$MultiBLiMP (pp) \\
\midrule
Russian & \cellcolor[RGB]{114,157,200}1.9 & \cellcolor[RGB]{140,175,209}+0.6{\tiny$\,\pm\,$1.0} & \cellcolor[RGB]{124,164,203}+1.1{\tiny$\,\pm\,$2.0} \\
Dutch & \cellcolor[RGB]{114,157,200}0.8 & \cellcolor[RGB]{219,158,166}$-$0.5{\tiny$\,\pm\,$0.2} & \cellcolor[RGB]{178,201,223}+0.6{\tiny$\,\pm\,$0.8} \\
Tamil & \cellcolor[RGB]{116,158,201}0.8 & \cellcolor[RGB]{235,239,243}+0.1{\tiny$\,\pm\,$1.5} & \cellcolor[RGB]{114,157,200}+1.2{\tiny$\,\pm\,$1.3} \\
Chinese & \cellcolor[RGB]{181,202,224}0.4 & \cellcolor[RGB]{202,216,231}+0.3{\tiny$\,\pm\,$1.7} &  \\
Hebrew & \cellcolor[RGB]{185,205,225}0.4 & \cellcolor[RGB]{210,129,139}$-$0.7{\tiny$\,\pm\,$0.9} & \cellcolor[RGB]{166,192,218}+0.7{\tiny$\,\pm\,$1.4} \\
Urdu & \cellcolor[RGB]{192,210,228}0.3 & \cellcolor[RGB]{235,239,243}+0.1{\tiny$\,\pm\,$0.1} & \cellcolor[RGB]{201,216,231}+0.4{\tiny$\,\pm\,$0.9} \\
Swahili & \cellcolor[RGB]{230,235,241}0.1 & \cellcolor[RGB]{170,195,220}+0.5{\tiny$\,\pm\,$1.6} &  \\
Japanese & \cellcolor[RGB]{237,240,244}0.1 & \cellcolor[RGB]{213,224,235}+0.2{\tiny$\,\pm\,$1.6} &  \\
Arabic & \cellcolor[RGB]{238,241,244}0.1 & \cellcolor[RGB]{207,119,130}$-$0.7{\tiny$\,\pm\,$0.9} & \cellcolor[RGB]{217,227,236}+0.3{\tiny$\,\pm\,$0.7} \\
Hindi & \cellcolor[RGB]{246,244,244}$-$0.0 & \cellcolor[RGB]{231,197,201}$-$0.3{\tiny$\,\pm\,$1.2} & \cellcolor[RGB]{227,233,240}+0.2{\tiny$\,\pm\,$0.6} \\
Norwegian & \cellcolor[RGB]{246,243,243}$-$0.0 & \cellcolor[RGB]{246,243,243}$-$0.0{\tiny$\,\pm\,$0.1} &  \\
Danish & \cellcolor[RGB]{238,217,219}$-$0.2 & \cellcolor[RGB]{215,225,236}+0.2{\tiny$\,\pm\,$0.2} & \cellcolor[RGB]{224,172,178}$-$0.7{\tiny$\,\pm\,$1.2} \\
Italian & \cellcolor[RGB]{237,214,217}$-$0.2 & \cellcolor[RGB]{234,205,208}$-$0.2{\tiny$\,\pm\,$1.9} & \cellcolor[RGB]{230,236,241}+0.2{\tiny$\,\pm\,$0.2} \\
Turkish & \cellcolor[RGB]{236,213,216}$-$0.2 & \cellcolor[RGB]{236,213,216}$-$0.2{\tiny$\,\pm\,$0.7} & \cellcolor[RGB]{246,245,245}$-$0.0{\tiny$\,\pm\,$0.5} \\
Basque & \cellcolor[RGB]{233,201,205}$-$0.3 & \cellcolor[RGB]{205,112,124}$-$0.8{\tiny$\,\pm\,$1.0} & \cellcolor[RGB]{230,192,197}$-$0.5{\tiny$\,\pm\,$2.4} \\
Swedish & \cellcolor[RGB]{232,199,203}$-$0.3 & \cellcolor[RGB]{193,210,228}+0.3{\tiny$\,\pm\,$1.6} & \cellcolor[RGB]{247,247,247}+0.0{\tiny$\,\pm\,$0.0} \\
Icelandic & \cellcolor[RGB]{231,195,199}$-$0.3 & \cellcolor[RGB]{237,214,217}$-$0.2{\tiny$\,\pm\,$1.2} & \cellcolor[RGB]{231,236,242}+0.1{\tiny$\,\pm\,$0.4} \\
English & \cellcolor[RGB]{228,185,190}$-$0.4 & \cellcolor[RGB]{235,208,212}$-$0.2{\tiny$\,\pm\,$0.3} & \cellcolor[RGB]{181,202,224}+0.6{\tiny$\,\pm\,$0.9} \\
Indonesian & \cellcolor[RGB]{218,153,161}$-$0.5 & \cellcolor[RGB]{247,247,247}$-$0.0{\tiny$\,\pm\,$2.6} &  \\
\midrule[\heavyrulewidth]
\multicolumn{4}{c}{\textbf{MP-STRUCT-CORE}} \\
\midrule
Language & Loss red. (\%) & $\Delta$BLiMP (pp) & $\Delta$MultiBLiMP (pp) \\
\midrule
Russian & \cellcolor[RGB]{114,157,200}2.0 & \cellcolor[RGB]{132,169,206}+0.7{\tiny$\,\pm\,$0.5} & \cellcolor[RGB]{114,157,200}+1.4{\tiny$\,\pm\,$0.7} \\
Japanese & \cellcolor[RGB]{114,157,200}1.2 & \cellcolor[RGB]{162,190,217}+0.5{\tiny$\,\pm\,$1.0} &  \\
Swedish & \cellcolor[RGB]{193,211,228}0.3 & \cellcolor[RGB]{231,195,200}$-$0.3{\tiny$\,\pm\,$1.4} & \cellcolor[RGB]{247,247,247}+0.0{\tiny$\,\pm\,$0.0} \\
Urdu & \cellcolor[RGB]{214,225,235}0.2 & \cellcolor[RGB]{232,237,242}+0.1{\tiny$\,\pm\,$0.2} & \cellcolor[RGB]{221,229,238}+0.2{\tiny$\,\pm\,$1.3} \\
Norwegian & \cellcolor[RGB]{217,227,236}0.2 & \cellcolor[RGB]{247,246,246}$-$0.0{\tiny$\,\pm\,$0.2} &  \\
Hindi & \cellcolor[RGB]{225,232,239}0.1 & \cellcolor[RGB]{204,109,121}$-$0.9{\tiny$\,\pm\,$2.4} & \cellcolor[RGB]{247,247,247}$-$0.0{\tiny$\,\pm\,$0.2} \\
Italian & \cellcolor[RGB]{242,243,245}0.0 & \cellcolor[RGB]{216,148,157}$-$0.6{\tiny$\,\pm\,$0.3} & \cellcolor[RGB]{172,196,220}+0.7{\tiny$\,\pm\,$0.5} \\
Swahili & \cellcolor[RGB]{245,241,241}$-$0.0 & \cellcolor[RGB]{183,204,224}+0.4{\tiny$\,\pm\,$1.5} &  \\
Hebrew & \cellcolor[RGB]{240,224,226}$-$0.1 & \cellcolor[RGB]{235,209,212}$-$0.2{\tiny$\,\pm\,$0.4} & \cellcolor[RGB]{133,170,207}+1.0{\tiny$\,\pm\,$2.0} \\
Chinese & \cellcolor[RGB]{238,218,220}$-$0.2 & \cellcolor[RGB]{193,211,228}+0.3{\tiny$\,\pm\,$1.3} &  \\
Danish & \cellcolor[RGB]{235,208,211}$-$0.2 & \cellcolor[RGB]{221,229,238}+0.2{\tiny$\,\pm\,$0.1} & \cellcolor[RGB]{247,247,247}+0.0{\tiny$\,\pm\,$0.0} \\
English & \cellcolor[RGB]{234,205,209}$-$0.2 & \cellcolor[RGB]{225,232,239}+0.1{\tiny$\,\pm\,$0.9} & \cellcolor[RGB]{200,215,230}+0.4{\tiny$\,\pm\,$0.7} \\
Basque & \cellcolor[RGB]{226,180,186}$-$0.4 & \cellcolor[RGB]{204,109,121}$-$1.5{\tiny$\,\pm\,$3.3} & \cellcolor[RGB]{234,238,242}+0.1{\tiny$\,\pm\,$1.1} \\
Indonesian & \cellcolor[RGB]{220,161,168}$-$0.5 & \cellcolor[RGB]{114,157,200}+0.8{\tiny$\,\pm\,$1.4} &  \\
Turkish & \cellcolor[RGB]{217,150,159}$-$0.6 & \cellcolor[RGB]{217,152,160}$-$0.5{\tiny$\,\pm\,$0.6} & \cellcolor[RGB]{240,223,225}$-$0.2{\tiny$\,\pm\,$0.5} \\
Dutch & \cellcolor[RGB]{217,149,158}$-$0.6 & \cellcolor[RGB]{222,167,174}$-$0.5{\tiny$\,\pm\,$0.9} & \cellcolor[RGB]{233,238,242}+0.1{\tiny$\,\pm\,$0.7} \\
Icelandic & \cellcolor[RGB]{209,126,136}$-$0.7 & \cellcolor[RGB]{204,109,121}$-$1.1{\tiny$\,\pm\,$2.0} & \cellcolor[RGB]{235,209,213}$-$0.3{\tiny$\,\pm\,$0.1} \\
Arabic & \cellcolor[RGB]{204,109,121}$-$0.8 & \cellcolor[RGB]{242,231,233}$-$0.1{\tiny$\,\pm\,$0.3} & \cellcolor[RGB]{204,109,121}$-$1.4{\tiny$\,\pm\,$0.2} \\
Tamil & \cellcolor[RGB]{204,109,121}$-$1.0 & \cellcolor[RGB]{204,109,121}$-$1.2{\tiny$\,\pm\,$1.7} & \cellcolor[RGB]{171,196,220}+0.7{\tiny$\,\pm\,$2.3} \\
\midrule[\heavyrulewidth]
\multicolumn{4}{c}{\textbf{MP-STRUCT-BCC}} \\
\midrule
Language & Loss red. (\%) & $\Delta$BLiMP (pp) & $\Delta$MultiBLiMP (pp) \\
\midrule
Dutch & \cellcolor[RGB]{198,214,230}0.3 & \cellcolor[RGB]{243,244,246}+0.0{\tiny$\,\pm\,$0.6} & \cellcolor[RGB]{189,208,227}+0.5{\tiny$\,\pm\,$0.9} \\
Chinese & \cellcolor[RGB]{221,229,238}0.2 & \cellcolor[RGB]{115,158,200}+0.8{\tiny$\,\pm\,$2.4} &  \\
English & \cellcolor[RGB]{224,231,239}0.1 & \cellcolor[RGB]{246,246,247}+0.0{\tiny$\,\pm\,$1.0} & \cellcolor[RGB]{232,198,202}$-$0.4{\tiny$\,\pm\,$0.3} \\
\bottomrule
\end{tabular}
\caption{Results for the \texttt{MP-STRUCT} variants with the 124M model trained on 100MB, relative to the baseline. Columns as in Table~\ref{tab:main_comparison_39m}. Languages are sorted by loss reduction within each block.}
\label{tab:mp_variants_124m_100mb}
\end{table*}

\begin{table*}[!t]
\centering
\footnotesize
\setlength{\tabcolsep}{4pt}
\renewcommand{\arraystretch}{0.86}
\begin{tabular}{l ccc}
\toprule
\multicolumn{4}{c}{\textbf{PCFG-order, uniform lexicon}} \\
\midrule
Language & Loss red. (\%) & $\Delta$BLiMP (pp) & $\Delta$MultiBLiMP (pp) \\
\midrule
Russian & \cellcolor[RGB]{114,157,200}3.1 & \cellcolor[RGB]{114,157,200}+1.3{\tiny$\,\pm\,$0.5} & \cellcolor[RGB]{114,157,200}+1.8{\tiny$\,\pm\,$1.9} \\
Japanese & \cellcolor[RGB]{114,157,200}1.6 & \cellcolor[RGB]{162,189,217}+0.8{\tiny$\,\pm\,$1.2} &  \\
Hebrew & \cellcolor[RGB]{158,187,216}1.0 & \cellcolor[RGB]{204,109,121}$-$2.2{\tiny$\,\pm\,$2.7} & \cellcolor[RGB]{152,183,214}+1.2{\tiny$\,\pm\,$1.8} \\
Tamil & \cellcolor[RGB]{195,212,229}0.6 & \cellcolor[RGB]{235,208,211}$-$0.4{\tiny$\,\pm\,$2.3} & \cellcolor[RGB]{163,190,217}+1.0{\tiny$\,\pm\,$0.9} \\
Arabic & \cellcolor[RGB]{200,216,231}0.5 & \cellcolor[RGB]{238,241,244}+0.1{\tiny$\,\pm\,$0.5} & \cellcolor[RGB]{227,234,240}+0.2{\tiny$\,\pm\,$0.6} \\
Chinese & \cellcolor[RGB]{202,216,231}0.5 & \cellcolor[RGB]{208,221,233}+0.4{\tiny$\,\pm\,$1.0} &  \\
English & \cellcolor[RGB]{228,234,240}0.2 & \cellcolor[RGB]{235,210,213}$-$0.3{\tiny$\,\pm\,$0.9} & \cellcolor[RGB]{240,225,227}$-$0.3{\tiny$\,\pm\,$0.6} \\
Danish & \cellcolor[RGB]{234,238,242}0.2 & \cellcolor[RGB]{228,234,240}+0.2{\tiny$\,\pm\,$0.1} & \cellcolor[RGB]{247,247,247}+0.0{\tiny$\,\pm\,$0.0} \\
Swedish & \cellcolor[RGB]{234,238,242}0.2 & \cellcolor[RGB]{220,229,237}+0.3{\tiny$\,\pm\,$0.8} & \cellcolor[RGB]{247,247,247}+0.0{\tiny$\,\pm\,$0.0} \\
Dutch & \cellcolor[RGB]{237,240,244}0.1 & \cellcolor[RGB]{242,229,231}$-$0.2{\tiny$\,\pm\,$0.9} & \cellcolor[RGB]{244,245,246}+0.0{\tiny$\,\pm\,$1.2} \\
Norwegian & \cellcolor[RGB]{240,243,245}0.1 & \cellcolor[RGB]{244,245,246}+0.0{\tiny$\,\pm\,$0.1} &  \\
Basque & \cellcolor[RGB]{242,244,245}0.1 & \cellcolor[RGB]{199,214,230}+0.5{\tiny$\,\pm\,$2.1} & \cellcolor[RGB]{204,109,121}$-$1.6{\tiny$\,\pm\,$2.7} \\
Indonesian & \cellcolor[RGB]{244,245,246}0.0 & \cellcolor[RGB]{204,109,121}$-$1.8{\tiny$\,\pm\,$2.4} &  \\
Swahili & \cellcolor[RGB]{246,242,243}$-$0.1 & \cellcolor[RGB]{114,157,200}+1.3{\tiny$\,\pm\,$1.6} &  \\
Urdu & \cellcolor[RGB]{245,241,242}$-$0.1 & \cellcolor[RGB]{242,232,233}$-$0.1{\tiny$\,\pm\,$0.2} & \cellcolor[RGB]{245,242,242}$-$0.1{\tiny$\,\pm\,$1.2} \\
Icelandic & \cellcolor[RGB]{241,229,231}$-$0.2 & \cellcolor[RGB]{217,152,160}$-$0.9{\tiny$\,\pm\,$0.9} & \cellcolor[RGB]{211,222,234}+0.5{\tiny$\,\pm\,$0.1} \\
Hindi & \cellcolor[RGB]{241,228,230}$-$0.2 & \cellcolor[RGB]{116,158,201}+1.2{\tiny$\,\pm\,$1.5} & \cellcolor[RGB]{239,220,222}$-$0.3{\tiny$\,\pm\,$0.5} \\
Italian & \cellcolor[RGB]{236,210,214}$-$0.4 & \cellcolor[RGB]{224,172,179}$-$0.7{\tiny$\,\pm\,$1.6} & \cellcolor[RGB]{246,245,245}$-$0.0{\tiny$\,\pm\,$0.7} \\
Turkish & \cellcolor[RGB]{226,180,186}$-$0.7 & \cellcolor[RGB]{222,167,174}$-$0.7{\tiny$\,\pm\,$0.5} & \cellcolor[RGB]{241,226,228}$-$0.2{\tiny$\,\pm\,$2.1} \\
\midrule[\heavyrulewidth]
\multicolumn{4}{c}{\textbf{PCFG-order, Zipfian lexicon}} \\
\midrule
Language & Loss red. (\%) & $\Delta$BLiMP (pp) & $\Delta$MultiBLiMP (pp) \\
\midrule
Russian & \cellcolor[RGB]{114,157,200}3.6 & \cellcolor[RGB]{114,157,200}+1.4{\tiny$\,\pm\,$0.3} & \cellcolor[RGB]{114,157,200}+1.9{\tiny$\,\pm\,$0.5} \\
Japanese & \cellcolor[RGB]{114,157,200}1.5 & \cellcolor[RGB]{172,196,221}+0.7{\tiny$\,\pm\,$1.8} &  \\
Tamil & \cellcolor[RGB]{120,161,202}1.5 & \cellcolor[RGB]{230,192,197}$-$0.5{\tiny$\,\pm\,$2.0} & \cellcolor[RGB]{198,214,230}+0.6{\tiny$\,\pm\,$1.2} \\
Hebrew & \cellcolor[RGB]{182,203,224}0.8 & \cellcolor[RGB]{116,158,201}+1.2{\tiny$\,\pm\,$0.3} & \cellcolor[RGB]{187,206,226}+0.7{\tiny$\,\pm\,$1.9} \\
Basque & \cellcolor[RGB]{183,203,224}0.7 & \cellcolor[RGB]{236,212,215}$-$0.3{\tiny$\,\pm\,$1.5} & \cellcolor[RGB]{220,160,168}$-$1.0{\tiny$\,\pm\,$2.4} \\
Norwegian & \cellcolor[RGB]{199,215,230}0.6 & \cellcolor[RGB]{247,246,246}$-$0.0{\tiny$\,\pm\,$0.1} &  \\
Arabic & \cellcolor[RGB]{211,223,234}0.4 & \cellcolor[RGB]{176,199,222}+0.7{\tiny$\,\pm\,$0.1} & \cellcolor[RGB]{233,203,207}$-$0.5{\tiny$\,\pm\,$0.7} \\
Chinese & \cellcolor[RGB]{212,223,235}0.4 & \cellcolor[RGB]{114,157,200}+1.3{\tiny$\,\pm\,$1.0} &  \\
English & \cellcolor[RGB]{221,230,238}0.3 & \cellcolor[RGB]{247,246,246}$-$0.0{\tiny$\,\pm\,$0.4} & \cellcolor[RGB]{246,243,244}$-$0.0{\tiny$\,\pm\,$0.8} \\
Swahili & \cellcolor[RGB]{222,230,238}0.3 & \cellcolor[RGB]{240,224,226}$-$0.2{\tiny$\,\pm\,$1.3} &  \\
Urdu & \cellcolor[RGB]{225,232,239}0.3 & \cellcolor[RGB]{243,244,245}+0.0{\tiny$\,\pm\,$0.1} & \cellcolor[RGB]{218,227,237}+0.4{\tiny$\,\pm\,$1.1} \\
Hindi & \cellcolor[RGB]{235,239,243}0.1 & \cellcolor[RGB]{244,237,238}$-$0.1{\tiny$\,\pm\,$1.6} & \cellcolor[RGB]{219,228,237}+0.3{\tiny$\,\pm\,$0.2} \\
Swedish & \cellcolor[RGB]{236,239,243}0.1 & \cellcolor[RGB]{229,189,194}$-$0.5{\tiny$\,\pm\,$0.7} & \cellcolor[RGB]{247,247,247}+0.0{\tiny$\,\pm\,$0.0} \\
Indonesian & \cellcolor[RGB]{241,243,245}0.1 & \cellcolor[RGB]{163,190,217}+0.8{\tiny$\,\pm\,$3.4} &  \\
Italian & \cellcolor[RGB]{245,240,241}$-$0.1 & \cellcolor[RGB]{210,127,137}$-$1.1{\tiny$\,\pm\,$1.8} & \cellcolor[RGB]{242,243,245}+0.1{\tiny$\,\pm\,$0.3} \\
Danish & \cellcolor[RGB]{243,236,237}$-$0.1 & \cellcolor[RGB]{241,243,245}+0.1{\tiny$\,\pm\,$0.3} & \cellcolor[RGB]{247,247,247}+0.0{\tiny$\,\pm\,$0.0} \\
Turkish & \cellcolor[RGB]{237,215,218}$-$0.4 & \cellcolor[RGB]{207,120,131}$-$1.2{\tiny$\,\pm\,$1.0} & \cellcolor[RGB]{207,220,233}+0.5{\tiny$\,\pm\,$1.4} \\
Dutch & \cellcolor[RGB]{236,211,215}$-$0.4 & \cellcolor[RGB]{202,216,231}+0.4{\tiny$\,\pm\,$0.7} & \cellcolor[RGB]{219,228,237}+0.3{\tiny$\,\pm\,$1.3} \\
Icelandic & \cellcolor[RGB]{235,209,212}$-$0.4 & \cellcolor[RGB]{239,242,244}+0.1{\tiny$\,\pm\,$1.2} & \cellcolor[RGB]{235,239,243}+0.2{\tiny$\,\pm\,$0.2} \\
\midrule[\heavyrulewidth]
\multicolumn{4}{c}{\textbf{PCFG-order, log-linear lexicon}} \\
\midrule
Language & Loss red. (\%) & $\Delta$BLiMP (pp) & $\Delta$MultiBLiMP (pp) \\
\midrule
Russian & \cellcolor[RGB]{114,157,200}2.6 & \cellcolor[RGB]{138,173,208}+1.0{\tiny$\,\pm\,$0.2} & \cellcolor[RGB]{114,157,200}+1.8{\tiny$\,\pm\,$0.7} \\
Japanese & \cellcolor[RGB]{114,157,200}1.8 & \cellcolor[RGB]{226,233,239}+0.2{\tiny$\,\pm\,$1.4} &  \\
Hebrew & \cellcolor[RGB]{154,184,214}1.1 & \cellcolor[RGB]{223,231,239}+0.2{\tiny$\,\pm\,$1.7} & \cellcolor[RGB]{204,218,232}+0.5{\tiny$\,\pm\,$2.2} \\
Chinese & \cellcolor[RGB]{192,210,227}0.6 & \cellcolor[RGB]{192,210,228}+0.5{\tiny$\,\pm\,$1.4} &  \\
Norwegian & \cellcolor[RGB]{213,224,235}0.4 & \cellcolor[RGB]{242,243,245}+0.1{\tiny$\,\pm\,$0.2} &  \\
Dutch & \cellcolor[RGB]{214,225,235}0.4 & \cellcolor[RGB]{234,206,209}$-$0.4{\tiny$\,\pm\,$1.4} & \cellcolor[RGB]{205,219,232}+0.5{\tiny$\,\pm\,$0.9} \\
Arabic & \cellcolor[RGB]{216,226,236}0.4 & \cellcolor[RGB]{226,233,240}+0.2{\tiny$\,\pm\,$0.4} & \cellcolor[RGB]{232,237,242}+0.2{\tiny$\,\pm\,$0.5} \\
Swedish & \cellcolor[RGB]{223,231,238}0.3 & \cellcolor[RGB]{243,234,235}$-$0.1{\tiny$\,\pm\,$0.8} & \cellcolor[RGB]{247,247,247}+0.0{\tiny$\,\pm\,$0.0} \\
Tamil & \cellcolor[RGB]{229,235,241}0.2 & \cellcolor[RGB]{202,216,231}+0.4{\tiny$\,\pm\,$3.8} & \cellcolor[RGB]{114,157,200}+2.0{\tiny$\,\pm\,$1.3} \\
English & \cellcolor[RGB]{231,236,241}0.2 & \cellcolor[RGB]{189,208,227}+0.5{\tiny$\,\pm\,$0.3} & \cellcolor[RGB]{222,167,174}$-$1.0{\tiny$\,\pm\,$1.1} \\
Swahili & \cellcolor[RGB]{240,242,245}0.1 & \cellcolor[RGB]{243,233,234}$-$0.1{\tiny$\,\pm\,$1.2} &  \\
Indonesian & \cellcolor[RGB]{244,236,237}$-$0.1 & \cellcolor[RGB]{229,189,194}$-$0.5{\tiny$\,\pm\,$4.7} &  \\
Danish & \cellcolor[RGB]{243,236,237}$-$0.1 & \cellcolor[RGB]{226,233,239}+0.2{\tiny$\,\pm\,$0.2} & \cellcolor[RGB]{247,247,247}+0.0{\tiny$\,\pm\,$0.0} \\
Hindi & \cellcolor[RGB]{242,230,231}$-$0.2 & \cellcolor[RGB]{162,190,217}+0.8{\tiny$\,\pm\,$1.4} & \cellcolor[RGB]{237,214,217}$-$0.4{\tiny$\,\pm\,$0.3} \\
Basque & \cellcolor[RGB]{242,229,231}$-$0.2 & \cellcolor[RGB]{237,214,217}$-$0.3{\tiny$\,\pm\,$1.9} & \cellcolor[RGB]{239,221,224}$-$0.3{\tiny$\,\pm\,$0.8} \\
Urdu & \cellcolor[RGB]{241,226,228}$-$0.2 & \cellcolor[RGB]{243,235,236}$-$0.1{\tiny$\,\pm\,$0.2} & \cellcolor[RGB]{247,247,247}+0.0{\tiny$\,\pm\,$1.0} \\
Icelandic & \cellcolor[RGB]{238,219,222}$-$0.3 & \cellcolor[RGB]{207,119,130}$-$1.2{\tiny$\,\pm\,$1.0} & \cellcolor[RGB]{231,236,241}+0.2{\tiny$\,\pm\,$0.3} \\
Italian & \cellcolor[RGB]{236,211,214}$-$0.4 & \cellcolor[RGB]{209,126,136}$-$1.1{\tiny$\,\pm\,$1.8} & \cellcolor[RGB]{241,227,229}$-$0.2{\tiny$\,\pm\,$0.4} \\
Turkish & \cellcolor[RGB]{234,205,208}$-$0.5 & \cellcolor[RGB]{224,173,180}$-$0.7{\tiny$\,\pm\,$0.9} & \cellcolor[RGB]{239,242,244}+0.1{\tiny$\,\pm\,$0.4} \\
\bottomrule
\end{tabular}
\caption{Results for \texttt{PCFG-order} with each lexicon (one block each) with the 124M/100MB configuration, relative to the baseline. Columns as in Table~\ref{tab:main_comparison_39m}. Languages are sorted by loss reduction within each block.}
\label{tab:art_lang_124m_100mb}
\end{table*}

\begin{figure}
\centering
\captionsetup{font=footnotesize}
\includegraphics[width=0.91\columnwidth]{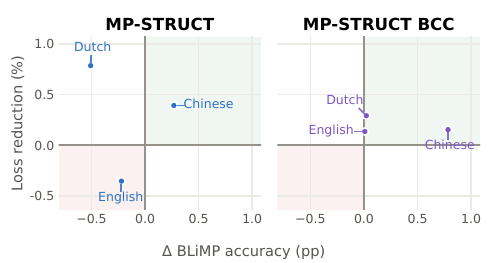}
\caption{\texttt{MP-STRUCT} (left) and \texttt{MP-STRUCT BCC} (right) with the 124M/100MB configuration, evaluated on English, Dutch, and Chinese, plotted as in Figure~\ref{fig:rq1_matrix}.}
\label{fig:bcc}
\end{figure}

\subsection{RQ2}\label{app:bcc}
Table~\ref{tab:mp_variants_124m_100mb} gives the numerical per-language results for \texttt{MP-STRUCT}, \texttt{MP-STRUCT CORE}, and \texttt{MP-STRUCT BCC} with the 124M model trained on 100MB, which underlie Figure~\ref{fig:rq2}. We further analyze the results of \texttt{MP-STRUCT BCC}, whose typological parameters are sampled from the linguistic structure of English, Dutch, and Chinese, and which we therefore evaluate on these three languages only.

Restricting the evaluation to these languages allows us to relate our results to those of \citet{mita2026principles}, who pre-pretrain a single multilingual BabyLM model on the same three languages. The two setups differ substantially, so absolute accuracies cannot be compared directly, but we expect each pre-pretraining language to shift BLiMP accuracy in the same direction in both.  Relative to \texttt{MP-STRUCT}, whose default settings are biased toward English structure, they find that \texttt{MP-STRUCT BCC} raises BLiMP accuracy for Dutch and Chinese while slightly lowering it for English. As Figure~\ref{fig:bcc} shows, our models display the same small gains for Dutch and Chinese, with all three languages shifting toward higher BLiMP accuracy, whereas for English the change is negligible and, unlike in their study, slightly positive.

At the level of individual phenomena, the correspondence is less clear. \texttt{MP-STRUCT BCC} improves English wh-islands, as they report, but \texttt{MP-STRUCT} does not degrade this paradigm in the first place, and the marked improvements and degradations they observe for other phenomena do not consistently recur in our results. Since our baseline accuracies closely match theirs, these differences likely stem from training. Their models learn three languages jointly, which may introduce cross-lingual transfer and interference, and are pre-pretrained with different hyperparameters.

We now turn to the \texttt{PCFG-order} languages. Unlike \texttt{MP-STRUCT BCC}, whose parameters cover only three typological profiles, each \texttt{PCFG-order} language is derived from the switch vector of its target language, which allows us to evaluate this approach on all 19 languages. Table~\ref{tab:art_lang_124m_100mb} reports the per-language values plotted in Figure~\ref{fig:rq2} for the uniform, Zipfian, and log-linear lexicons, with the 124M model trained on 100MB. Across lexicons, two languages respond in the same way, Russian and Japanese, which show the largest loss reductions under all three, as with \texttt{k-Shuffle Dyck}. Languages sharing the same switch vector, however, do not necessarily respond alike, suggesting that the effect depends more on the target natural language than on the artificial language itself. Changes in BLiMP and MultiBLiMP accuracy are mostly small and vary across seeds, which motivates a closer look at individual test items and phenomena.

\begin{figure*}[t]
\centering
\captionsetup{font=footnotesize}
\begin{subfigure}[t]{0.49\textwidth}
  \vspace{0pt}\centering
  \includegraphics[width=\linewidth]{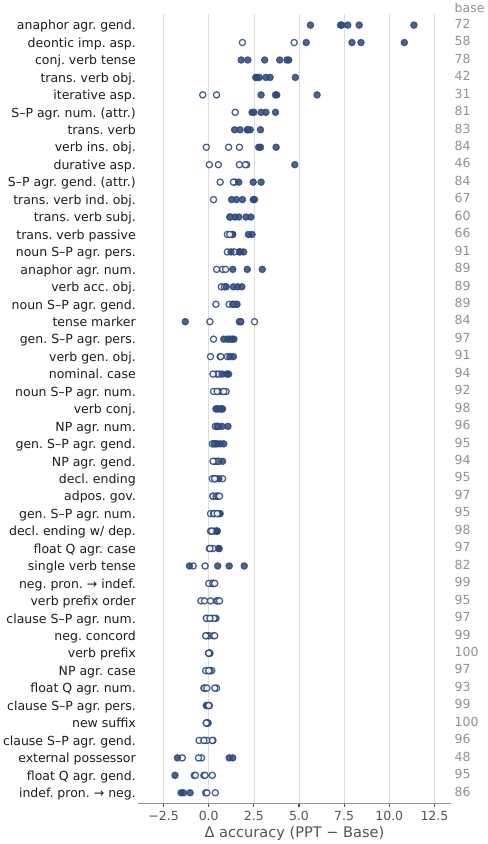}
  \caption{Russian}
  \label{fig:paradigms_ru_all}
\end{subfigure}\hfill
\begin{minipage}[t]{0.49\textwidth}
  \vspace{0pt}
  \begin{subfigure}{\linewidth}
    \centering
    \includegraphics[width=0.92\linewidth]{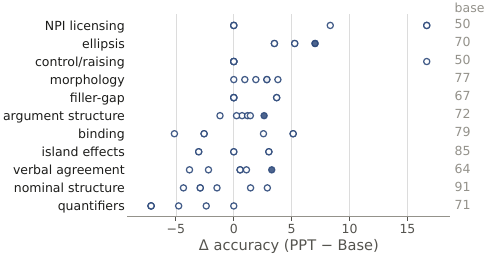}
    \caption{Japanese}
    \label{fig:paradigms_jp}
  \end{subfigure}\\[1mm]
  \begin{subfigure}{\linewidth}
    \centering
    \includegraphics[width=0.92\linewidth]{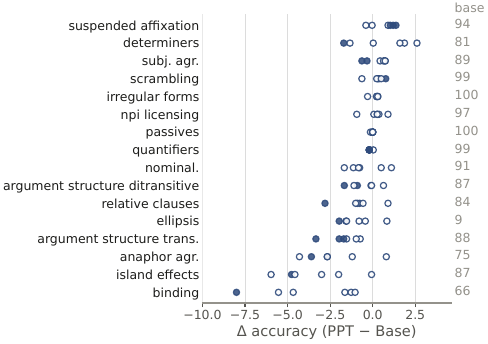}
    \caption{Turkish}
    \label{fig:paradigms_tr}
  \end{subfigure}
\end{minipage}
\caption{Change in accuracy relative to the baseline for all phenomena in Russian, Japanese, and Turkish (124M/100MB). Notation as in Figure~\ref{fig:paradigms_three}.}
\label{fig:paradigms_all}
\end{figure*}

Figure~\ref{fig:paradigms_all} shows the full set of phenomena for Russian, Japanese, and Turkish, whereas Figure~\ref{fig:paradigms_three} in Section~\ref{sec:beyond} includes only the five top-performing phenomena for Russian and Japanese and the five worst-performing for Turkish. In Russian, most paradigms improve, often with seeds agreeing in direction, while only a few show small declines. In Japanese, changes are mostly small and inconsistent across seeds, with the largest ones occurring in paradigms that contain very few minimal pairs. In Turkish, most phenomena stay close to the baseline, and the overall decline stems mainly from binding, island effects, anaphor agreement, and argument structure, again with considerable variation across seeds.

\clearpage

\end{document}